\documentclass{article}
\usepackage{iftex}
\ifPDFTeX
\else
\fi
\usepackage{ijcai27}
\usepackage[T1]{fontenc}
\usepackage{times}
\usepackage{url}
\usepackage[hidelinks]{hyperref}
\hypersetup{pdftitle={WWD-Bench: A Road-Image Benchmark for Wrong-Way Vehicle Grounding with Cue-Grounded Reasoning},pdfauthor={Haoyue Zhang, Da Yan, Tianshi Che, Tonghui Li, Yang Zhou, Saugat Adhikari, Qing Chang},pdfsubject={Preprint with appendices},pdfkeywords={wrong-way driving, visual grounding, vision-language models}}
\usepackage[utf8]{inputenc}
\usepackage[small]{caption}
\usepackage{graphicx}
\usepackage{amsmath,amssymb,array,booktabs}
\usepackage{placeins}
\ifPDFTeX
\else

\fi

\title{WWD-Bench: A Road-Image Benchmark for Wrong-Way Vehicle Grounding with Cue-Grounded Reasoning}
\author{
Haoyue~Zhang$^1$\and\allowbreak Da~Yan$^2$\and\allowbreak
Tianshi~Che$^3$\and\allowbreak Tonghui~Li$^3$\and\allowbreak
Yang~Zhou$^3$\and\allowbreak Saugat~Adhikari$^4$\And Qing~Chang$^5$\\
\affiliations
$^1$Cornell University\\
$^2$Indiana University Bloomington\\
$^3$Auburn University\\
$^4$Sonoma State University\\
$^5$Neel-Schaffer, Inc.\\
\emails
hz783@cornell.edu, yanda@iu.edu, tzc0029@auburn.edu, tzl0065@auburn.edu,\\
yangzhou@auburn.edu, adhikarisa@sonoma.edu, qing.chang@neel-schaffer.com
}

\begin{document}
\maketitle
\thispagestyle{plain}
\begin{abstract}
Wrong-way driving (WWD) causes hundreds of deaths each year in the United States. Detecting WWD from an image requires reasoning from road cues (e.g., signs, dividers, pavement markings) to a lane's permitted direction and comparing it with vehicle orientation. We introduce WWD-Bench, a 581-image benchmark combining collected scenes with synthetic WWD examples to address data scarcity. It contains 434 wrong-way vehicle boxes and 1,413 regions of diverse road cues. Each image has two alternative explanation targets: a detailed five-step trace from visual cues to the WWD judgment, or a concise paragraph. We establish a reasoning-capable vision-language model (VLM) baseline by adapting Qwen3-VL-32B-Thinking. Its image-level presence head predicts whether an image contains a WWD vehicle and conditions the decoder's generation of explanations and boxes. As auxiliary training aids, training also uses cue-annotated inputs (withheld at test time) and a geometry loss for box coordinates. With concise explanations, the baseline achieves 83.6\% mean test F1 at IoU 0.75. Ablations show that removing presence conditioning lowers mean F1 by 10 percentage points and increases false alarms, while removing the cues from training lowers mean F1 by $\sim$5 points. WWD-Bench provides a benchmark and strong VLM baseline for future research on cue-based WWD grounding.

\end{abstract}

\begin{figure*}[t]
\centering
\includegraphics[width=\textwidth]{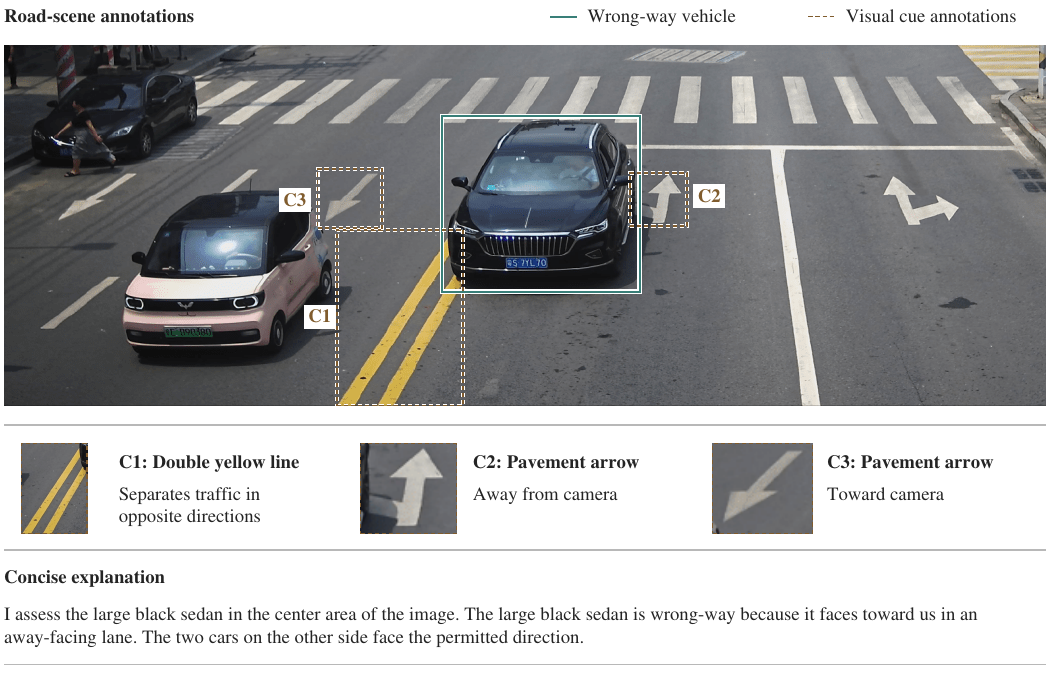}
\caption{\textbf{Image, visual cue annotations, and an explanation in WWD-Bench.} The solid box marks the wrong-way vehicle; dashed boxes identify visual cue annotations. The double yellow centerline (C1) separates traffic traveling in opposite directions. The pavement arrows show the permitted direction on each side: away from the camera on the sedan's side (C2), and toward the camera on the other side (C3). The black sedan faces the camera, against its lane direction. The concise explanation is excerpted from the image-only annotation target. Overlays are reader guides: both training views use the original image, and cue-annotated training adds cue names and coordinates as text. Test inputs contain no annotation text or boxes.}
\label{fig:dataset-example}
\end{figure*}

\section{Introduction}
Wrong-way driving (WWD) remains a serious road-safety problem. Although relatively uncommon, wrong-way collisions on high-speed divided highways are particularly severe and often involve head-on impacts \cite{ntsb2012wrongway}. In the United States, wrong-way crashes on divided highways caused 5,730 deaths from 2014 to 2023 \cite{haroon2026wrongway}. The National Transportation Safety Board (NTSB) identifies monitoring, intervention, and driver-support systems among the relevant countermeasures \cite{ntsb2012wrongway}. These needs motivate visual detection methods that identify potentially wrong-way vehicles and provide inspectable evidence, enabling roadway monitoring personnel to respond promptly.

Several video-based approaches detect and track vehicles across frames to compare their trajectories with permitted traffic movements. Usmankhujaev et al. \shortcite{usmankhujaev2020wrong} define valid movements using manually specified entry and exit regions. Haghighat and Sharma \shortcite{haghighat2023ptz} infer roadway regions and permitted travel directions from tracked vehicles, and recalibrate these criteria after camera movement. These methods exploit temporal evidence, but their decisions depend on observing vehicle trajectories; after a change in camera view, sufficient vehicle observations may also be needed to re-establish the relevant traffic patterns. This dependence can constrain timely assessment in dynamic settings, such as mobile patrols across complex urban road networks.

We study a complementary task: determining from a single road image whether a vehicle is traveling against the permitted direction of its lane. This removes the need to wait for a trajectory, but introduces a distinct reasoning challenge. The judgment requires inferring lane-level traffic direction from visual cues, such as pavement arrows, signs, and roadway dividers, and relating that direction to the vehicle's orientation. Thus, wrong-way vehicle grounding is not simply a matter of detecting a vehicle: it requires compositional visual reasoning over the vehicle, its lane, and the cues that establish the lane's direction. 
In Figure~\ref{fig:dataset-example}, the double yellow centerline separates lanes of opposing traffic, while the pavement arrows indicate the permitted direction of travel in each lane. Although the black sedan faces the camera, it is in a lane whose permitted direction is away from the camera, making it a wrong-way vehicle. 

A conventional object detector may localize vehicles including the black sedan without resolving the above relationship. Vision-language models (VLMs), by contrast, offer a framework for jointly interpreting scene content and language, making them a promising basis for cue-grounded vehicle localization and explanation. However, whether they can reliably identify the relevant cues, infer lane direction, and connect that inference to a vehicle remains an open empirical question. We therefore study \emph{wrong-way vehicle grounding}: localizing potentially wrong-way vehicles in road images and explaining the judgment with evidence grounded in the image. Evaluation must therefore distinguish vehicle localization, lane-direction inference, and whether the visual cues cited in the explanation support the judgment.

To support the study of this task, we introduce WWD-Bench, a road-image benchmark for wrong-way vehicle grounding. Collecting real-world images with reliable annotations across diverse visual cues is challenging. We therefore complement collected road scenes with photorealistic synthetic examples, created by compositing wrong-way vehicles into real road images, to provide sufficient examples across diverse visual-cue scenarios. 
We also establish a reasoning-capable VLM baseline by adapting Qwen3-VL-32B-Thinking to localize wrong-way vehicles and explain its judgments. Our main contributions are as follows:

\begin{itemize}
\item \textbf{A road-image benchmark.} WWD-Bench contains 581 images, 434 wrong-way vehicle bounding boxes, and 1413 visual-cue annotations. It combines collected road scenes with photorealistic synthetic WWD examples. Each image includes two alternative explanation targets: a five-step trace from visual-cue interpretation to the final WWD judgment, and a concise paragraph. To prevent known shared backgrounds from crossing training/validation/test splits, images known to derive from the same road scene (including synthetic examples composited onto it) are assigned to the same split.

\item \textbf{A presence-conditioned VLM baseline.} Motivated by the VLM's strong ability to assess image-level wrong-way vehicle presence, we equip Qwen3-VL-32B-Thinking with a binary presence head. Its prediction conditions the VLM decoder as it generates explanations and bounding boxes. This presence conditioning improves wrong-way vehicle detection F1@0.75 by 10.01 percentage points, to 83.57\%.

\item \textbf{Visual-cue supervision during training.} Each training image has an image-only input and a paired input with cue names and locations to help the model learn which road cues support a wrong-way judgment. These annotations are withheld at test time. Training with cue annotations improves wrong-way vehicle detection F1@0.75 by 4.9 percentage points compared with training without them.

\item \textbf{Geometry-aware coordinate supervision.} To improve vehicle bounding boxes, we add L1 and GIoU losses on soft box coordinates derived from teacher-forced token probabilities, alongside token cross-entropy. This improves wrong-way vehicle detection F1@0.75 by 5.5 percentage points compared with training without these losses.
\end{itemize}

\section{Related Work}
\label{sec:related}
\paragraph{Wrong-Way Vehicle Detection.}
Tracking-based detectors compare vehicle motion with entry--exit regions \cite{usmankhujaev2020wrong}, configured directions \cite{rahman2020wrongway}, or estimated lane directions \cite{suttiponpisarn2022autonomous}. Haghighat and Sharma \shortcite{haghighat2023ptz} handle pan--tilt--zoom camera changes. Liu et al.\ \shortcite{liu2026adaptive} combine road segmentation, historical trajectories, and adaptive calibration; Kim et al.\ \shortcite{kim2026lidar} compare LiDAR tracks with HD-map lane directions. These methods use temporal observations or mapped lane directions. For single-frame detection, Majumder et al.\ \shortcite{majumder2026wwd} combine Hough-based road boundaries with YOLOv5 front/rear orientation classes. WWD-Bench studies the complementary reasoning problem: relating a vehicle's orientation to the permitted direction of its own lane using visible cues. It pairs visual cue annotations and textual explanations with wrong-way vehicle bounding boxes, making the annotated basis for that judgment explicit.

\paragraph{Traffic Benchmarks and the 2026 AI City Challenge.}
TAR and TAR-Bench provide ten video-understanding tasks with reasoning traces \cite{zhang2026tar}. The challenge's FETV evaluation includes WWD and requires structured attributes and descriptions, locating events by grid cells and lane indices \cite{abduljawad2026fetv}. UniTraffic-Agent reasons jointly over timestamped frames for these tasks \cite{li2026unitraffic}. RoadSafe365 evaluates safety-event video QA and captions \cite{liu2026roadsafe}; nuReasoning supports spatial, decision, and counterfactual reasoning with multi-sensor clips \cite{huang2026nureasoning}. WWD-Bench instead targets single-image WWD vehicle localization evaluated by spatial IoU, with separately annotated visual cues.

\paragraph{Grounded Driving Explanations.}
LLaVA enables multimodal instruction following \cite{liu2023visual}; BDD-X explains driving actions \cite{kim2018bddx}, and DriveLM links perception, prediction, and planning questions \cite{sima2024drivelm}. DRAMA jointly localizes and captions risk objects \cite{malla2023drama}. PJ-X and Visual CoT connect explanations or reasoning steps with image regions \cite{park2018multimodal,shao2024visualcot}. WWD-Bench specializes region-grounded explanations to lane-direction conflicts. Separate visual cue annotations and vehicle bounding boxes distinguish the visual cues from the wrong-way vehicles: a supporting arrow or divider need not overlap the vehicle. Paired five-step and concise annotations permit comparisons of explanation supervision. Table~\ref{tab:related-comparison} contrasts the tasks.

\paragraph{Coordinate Generation.}
DETR predicts boxes from object queries \cite{carion2020detr}; Pix2Seq generates coordinate tokens \cite{chen2022pix2seq}. Our presence head instead makes a single image-level judgment that conditions the VLM decoder. The decoder generates explanations and box-coordinate tokens through the same language-generation pathway, with auxiliary L1 and GIoU supervision on differentiable coordinate estimates \cite{rezatofighi2019giou}.

\section{WWD-Bench}
\label{sec:dataset}
\paragraph{Wrong-Way Vehicle Definition.}
The benchmark represents wrong-way vehicle grounding through three linked annotations: the vehicle to be localized, the visual cues that establish lane direction, and an explanation connecting them. We annotate a four-wheeled motor vehicle as wrong-way if its orientation opposes its lane's permitted direction or it faces an entrance where entry from that side is prohibited. Lane direction is inferred from visual cues and the collection's right-hand-traffic convention, independently of vehicle orientation. Figure~\ref{fig:dataset-example} shows how the centerline, pavement arrows, and vehicle orientation jointly determine the label. Figure~\ref{fig:scene-evidence} shows two vehicles facing the camera on opposite sides of a divider, only one of which is wrong-way. Vehicles with ambiguous lane assignment or orientation remain unannotated.

\subsection{Collection and Annotations}
To address the scarcity of annotated WWD scenes, WWD-Bench combines collected road images with synthetic examples created by compositing wrong-way vehicles into real road images using \href{https://www.adobe.com/express/}{Adobe Express}. \href{https://www.cvat.ai/}{CVAT} was used to annotate vehicles and visual cues with bounding boxes. Collected sources include Brazil's BR-277 traffic-camera footage and fixed-camera normal-traffic images from Montreal. Per-image collected/synthetic provenance remains incomplete (Appendix~\ref{app:data}).

\begin{table}[t]\centering\small
\setlength{\heavyrulewidth}{.65pt}\setlength{\lightrulewidth}{.5pt}
\setlength{\tabcolsep}{3pt}\renewcommand{\arraystretch}{1.07}
\begin{tabular*}{\columnwidth}{@{\extracolsep{\fill}}lrrrrr@{}}\toprule
& \multicolumn{3}{c}{Images} & & Background\\
\cmidrule(lr){2-4}
Split & Positive & Normal & Total & Boxes & Groups\\\midrule
Train &257&92&349&261&145\\
Validation &85&31&116&86&48\\
Test &86&30&116&87&48\\\midrule
Total &428&153&581&434&241\\\bottomrule
\end{tabular*}
\caption{\textbf{Composition of WWD-Bench.} Each bounding box annotates one wrong-way vehicle. Each known background group belongs to a single split.}
\label{tab:splitmain}
\end{table}

Each image has an image-level presence label, wrong-way vehicle bounding boxes, visual cue annotations, and two alternative explanation annotations. A box specifies its left, top, right, and bottom edges normalized by the image width or height. Vehicle bounding boxes identify the objects to be grounded, whereas visual cue annotations identify the signs, markings, and other scene elements used to infer lane direction. This distinction separates locating a vehicle from explaining why it is wrong-way. Normal images have empty wrong-way vehicle box lists but retain visual-cue annotations.

Of the 581 images, 428 contain an annotated wrong-way vehicle and 153 contain none (Table~\ref{tab:splitmain}). Among the positive images, 422 contain one and six contain two, yielding 434 vehicle bounding boxes. All 581 images contain visual-cue annotations: 1,413 regions in 11 categories (Table~\ref{tab:cue-counts}). Pavement markings are the most frequent category, with 488 regions in 333 images, followed by traffic signals and double yellow lines. Images may contain multiple cue categories; 394 do so. The categories provide complementary information: a centerline may separate opposing lanes, while an arrow or sign specifies the direction permitted in a particular lane.

Figure~\ref{fig:dataset-example} illustrates this relationship. Both the black sedan and the small car face the camera, but they occupy opposite sides of the double yellow line. The arrow beside the black sedan points away from the camera, so only that sedan is annotated as wrong-way. The explanation links the vehicle's orientation to its own lane rather than treating a front-facing vehicle as inherently wrong-way. Bounding-box and explanation annotations underwent model-assisted review followed by human adjudication of disputed cases (Appendix~\ref{app:data}).

\begin{table}[t]
\centering\small
\setlength{\heavyrulewidth}{.65pt}\setlength{\lightrulewidth}{.5pt}
\setlength{\tabcolsep}{4pt}\renewcommand{\arraystretch}{1.04}
\begin{tabular*}{\columnwidth}{@{\extracolsep{\fill}}lrr@{}}
\toprule
Visual-cue category & Regions & Images\\
\midrule
Pavement marking &488&333\\
Traffic signal &341&163\\
Double yellow line &226&221\\
Sign &122&104\\
Separator &81&80\\
Sign back &75&59\\
Road divider &48&48\\
Wrong-way sign &18&18\\
Lane boundary &11&9\\
Sign face &2&2\\
Road edge &1&1\\
\midrule
All visual cues &1,413&581\\
\bottomrule
\end{tabular*}
\caption{\textbf{Visual-cue annotations by category.} Regions count individual annotated cue boxes; images count distinct images containing that category. Categories are multi-label: 394 images contain more than one cue category, so the image counts must not be summed. Category names retain the distinctions in the annotation schema. The 434 wrong-way vehicle bounding boxes are separate detection targets and are not included here.}
\label{tab:cue-counts}
\end{table}

\subsection{Training Views and Explanation Styles}
To supervise the connection between visual cues and a WWD judgment, each training image has an image-only input and a cue-annotated input that names and locates visual cues in the prompt. Cue annotations are text containing category names, local identifiers, and normalized coordinates; they are not drawn onto the image. Both views use the same photograph and ground-truth boxes. Thus, the 349 training images yield 698 records per explanation style, without increasing the number of distinct scenes. The no-cue ablation uses two copies of each image-only record, including its paired explanation annotation, to preserve this record count. Validation and test inputs contain no visual-cue annotations, ground-truth labels, explanations, or boxes, requiring the model to infer lane direction and vehicle orientation from the image.

Explanation annotations vary independently of the input view. The five-step reasoning trace identifies visual cues, infers the lane's permitted direction, assigns the vehicle to a lane, determines its orientation, and compares the two directions. The concise paragraph states the relevant visual cues and judgment without a prescribed sequence. Figure~\ref{fig:supervision} illustrates both annotations for the same vehicle.

\subsection{Background-Disjoint Splits}
Of the 581 images, 425 share a known background with another image. A background may occur in images both with and without wrong-way vehicles (Figure~\ref{fig:scene-evidence}b). Images with the same known road background are assigned to one of 241 groups, and each group belongs to a single split. Assignment balances class and source composition without using model results; grouping is based on documented scene relationships.

\section{Presence-Conditioned Vehicle Grounding}
\label{sec:method}
\begin{figure*}[!t]
\centering
\includegraphics[width=\textwidth]{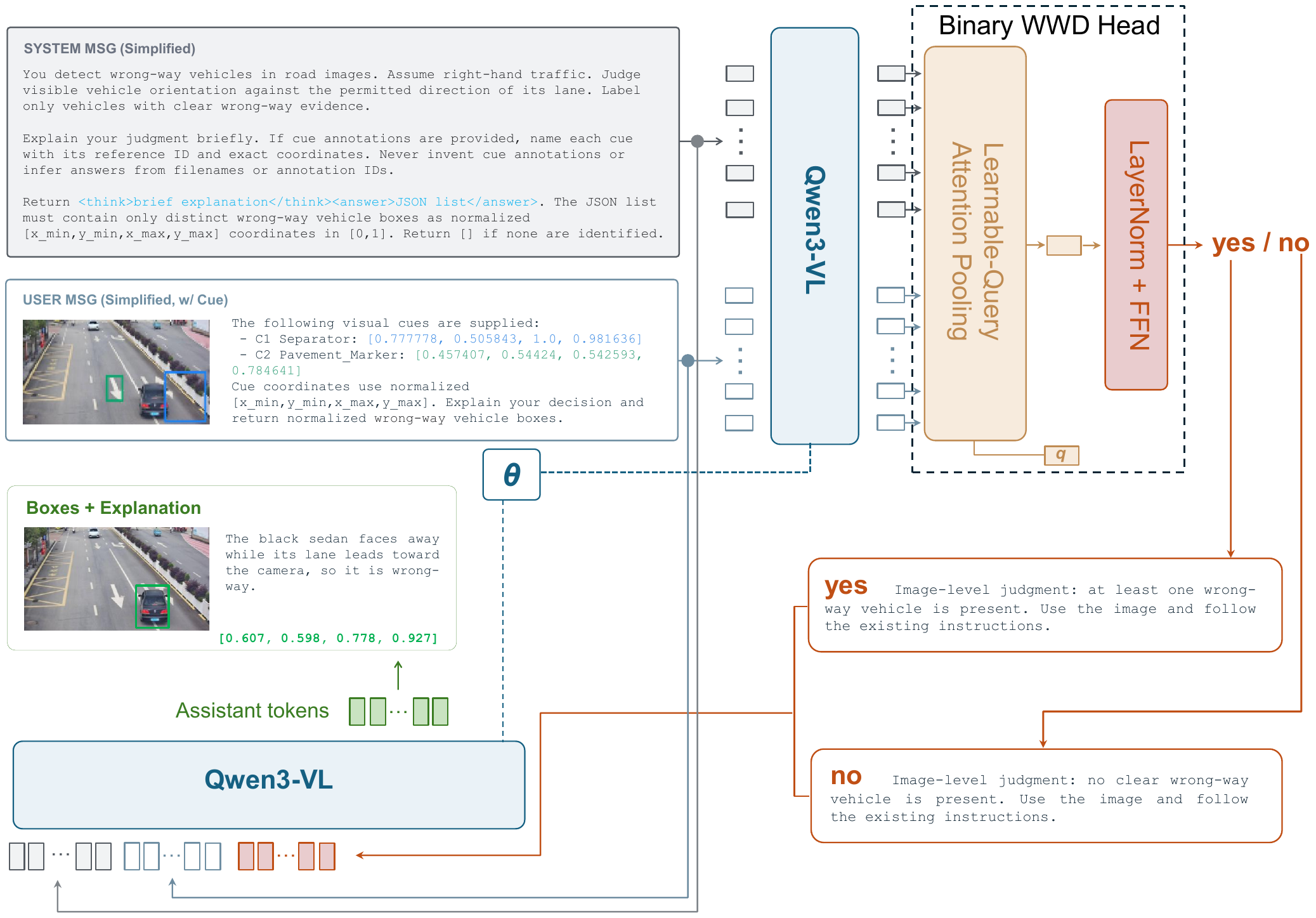}
\caption{\textbf{Presence-conditioned wrong-way vehicle grounding.} The image and system/user messages are encoded by Qwen3-VL. A binary presence head pools the final decoder states of the unhinted input prefix. Its yes/no prediction selects the textual hint appended to USER for a second pass through the shared model, which generates an explanation and bounding boxes for either label. The cue-annotated USER message illustrates a training view; visual cue annotations are omitted from both passes at test time, and training uses the ground-truth rather than predicted presence label. Messages, token groups, and the output example are simplified for illustration. Table~\ref{tab:system-prompt} and Appendix~\ref{sec:training-inference-inputs} give the full prompt and hints.}
\label{fig:architecture}
\end{figure*}

For an image $I$ with ground-truth wrong-way vehicle bounding boxes $B$, the presence label is $y=\mathbf{1}[|B|>0]$. We adapt Qwen3-VL-32B-Thinking \cite{qwen2025qwen3vl} with a binary presence head and retain its native language decoder for explanations and box generation. At inference, the first pass assesses image-level wrong-way vehicle presence; its yes/no prediction conditions the second pass, which localizes the vehicles and explains the judgment (Figure~\ref{fig:architecture}). Visual-cue annotations and geometry losses provide additional supervision during training.

\begin{table*}[t]
\centering\small
\begin{tabular}{@{}p{\textwidth}@{}}
\toprule
\textbf{SYSTEM message $s$ (verbatim; unchanged between the two passes)}\\[3pt]
You detect wrong-way four-wheeled motor vehicles in road images. Use right-hand traffic for this dataset. Judge visible vehicle orientation, not measured movement. Assess only vehicles that are clear enough to judge reliably; leave very distant or unclear vehicles unassessed. Without clear wrong-way evidence, do not label a vehicle wrong-way.
\par\smallskip
Explain your decision in one brief natural paragraph in simple English. Clearly identify the vehicles you discuss and preserve uncertainty. Keep the explanation concise.
\par\smallskip
If visual cues are supplied, begin the paragraph with one short sentence naming each supplied cue, its C reference and its exact coordinate string. If no cues are supplied, omit that sentence and do not invent supplied cue references or coordinates. Never infer the answer from filenames or annotation identifiers.
\par\smallskip
Return exactly \texttt{<think>}brief explanation\texttt{</think><answer>}JSON list\texttt{</answer>}. The answer must contain only wrong-way vehicle boxes as normalized \texttt{[x\_min,y\_min,x\_max,y\_max]} in [0,1], with finite numbers, \texttt{x\_min<x\_max} and \texttt{y\_min<y\_max}. Return \texttt{[]} if none is identified. Do not include cue boxes, normal-vehicle boxes, duplicate boxes, labels or prose in the answer.\\
\midrule
\textbf{USER message $p$ (verbatim task text following the image)}\\[3pt]
Identify any wrong-way vehicles in this image. Explain your decision in simple English and return their normalized vehicle boxes in the required format.\\
\bottomrule
\end{tabular}
\caption{\textbf{Actual prompts for the concise baseline.} The native chat template places the system message before the user message, which contains the image and task text. Figure~\ref{fig:architecture} uses simplified wording; the complete conditioning sentences appear in Appendix~\ref{sec:training-inference-inputs}. The same system message is used for training and inference; visual-cue annotations are supplied only in cue-annotated training inputs.}
\label{tab:system-prompt}
\end{table*}

\subsection{Presence-Conditioned Generation}
\paragraph{Shared Vision--Language Backbone.}
The system message specifies the task and response format; the user message supplies the image and instruction. Table~\ref{tab:system-prompt} gives the concise version verbatim. The frozen vision encoder and mergers supply image features to the causal language decoder. Both passes share rank-16 LoRA adapters \cite{hu2022lora} on its attention and feed-forward projections; all pretrained weights, including the vocabulary projection, remain frozen.

\paragraph{Image-Level Presence Head.}
Let $H\in\mathbb{R}^{L\times5120}$ be the final RMSNorm output after decoder block 64, before the vocabulary projection, for the image--text prefix up to the assistant boundary, without a class hint. The head learns a single query $q\in\mathbb{R}^{1\times256}$ shared by all images. Write $P$ with subscripts for distinct learned affine maps (including biases), applied rowwise. We form the memory $M=P_{\rm in}(\mathrm{LN}(H))\in\mathbb{R}^{L\times256}$. For each of four heads $j$, let $Q_j=P_{Qj}(q)$, $K_j=P_{Kj}(M)$, and $V_j=P_{Vj}(M)$, each of width 64. The pooled feature is
\begin{equation}
\begin{aligned}
a_j &= \operatorname{softmax}_{L}\!\left(Q_jK_j^\top/\sqrt{64}\right)V_j,\\
a &= P_O\!\left([a_1\Vert a_2\Vert a_3\Vert a_4]\right).
\end{aligned}
\label{eq:query-pool}
\end{equation}
Here $\Vert$ concatenates features. The softmax spans all $L$ unpadded prefix positions, with no additional attention mask. The first residual uses the original query $q$:
\begin{equation}
\begin{aligned}
u &= \mathrm{LN}_1(q+a),\\
v &= \mathrm{LN}_2\!\left(u+P_2(\mathrm{GELU}(P_1(u)))\right),\\
z &= P_c(v), \qquad \hat y=\mathbf{1}[\sigma(z)\geq0.5].
\end{aligned}
\label{eq:query-readout}
\end{equation}
$P_1$ expands 256 features to 512; $P_2$ restores 256. The head operates in FP32 without detaching $H$ during training. Its only output is the scalar logit $z$, not box coordinates.

\paragraph{Second-Pass Generation.}
In the second pass we retain the system message and append the predicted yes/no hint $h(\hat y)$ to the \emph{user} message. The predicted class is passed to the second pass only through this text: the decoder re-encodes the image and instruction and generates an explanation followed by vehicle bounding boxes through its native vocabulary projection. Coordinates are normalized by image width and height and ordered as $(x_{\min},y_{\min},x_{\max},y_{\max})$. We evaluate the decoder's generated list without overriding it based on the predicted class; a negative prediction does not force an empty list.

\subsection{Visual-Cue Supervision During Training}
Each training image provides two views: an image-only input and a cue-annotated input. Both contain the same image and task instruction; the cue-annotated user message additionally lists visual-cue categories, reference IDs, and normalized bounding-box coordinates. This paired supervision associates the explanation with relevant visual cues while also training the model without supplied annotations. Ground-truth wrong-way vehicle boxes remain identical across views and explanation styles.

In each view, the presence head receives the input prefix without the class label or annotated response. Its binary cross-entropy (BCE) loss uses the ground-truth label $y$. The decoder is conditioned on $h(y)$ and trained by teacher forcing on the annotated explanation and ground-truth boxes (Figure~\ref{fig:method-map}a). At test time, neither pass receives visual-cue annotations, and the decoder is conditioned on the predicted label.

\subsection{Geometry-Aware Coordinate Supervision}
\begin{figure*}[!t]
\centering
\includegraphics[width=\textwidth]{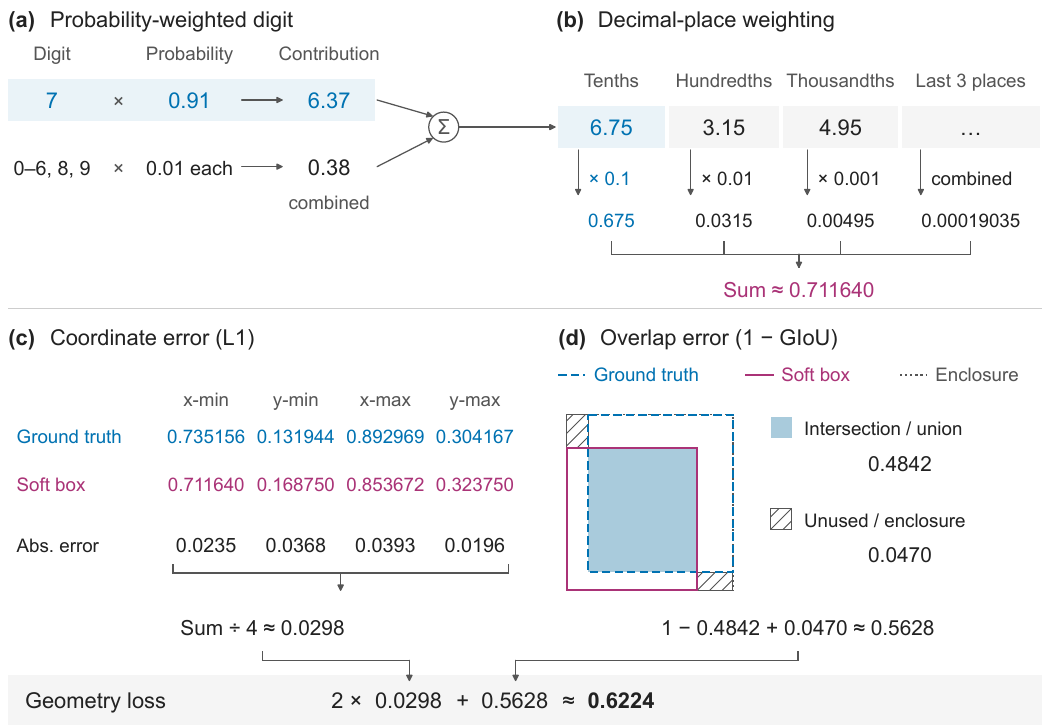}
\caption{\textbf{Geometry supervision.} (a) At the first fractional position, digit 7 contributes $7\times0.91=6.37$; the other nine digits together contribute 0.38. Their sum is the soft digit, 6.75. (b) Each soft digit contributes according to its decimal place; the last three places are grouped. Adding the contributions gives a soft coordinate. (c--d) Coordinate error and overlap error compare the same boxes; arrows identify their respective terms in the total loss. Teacher-forced probabilities are illustrative and displayed values are rounded. The full calculation appears in the text.}
\label{fig:geometry-example}
\end{figure*}

Token cross-entropy (CE) supervises coordinate digits as categorical tokens, without distinguishing their decimal place values or the resulting box overlap. We therefore add a differentiable geometry loss to the language decoder. It acts on predicted digit probabilities during teacher-forced training, not on coordinates parsed from an argmax token sequence. Figure~\ref{fig:geometry-example} illustrates how digit probabilities yield a soft box and how the two geometry terms supervise its position and overlap.

\paragraph{From Token Probabilities to Coordinates.}
The annotated answer specifies the positions and order of the four coordinates of each vehicle. At every digit position, we use the preceding decoder position's logits, as in causal next-token prediction. Each distribution is conditioned on the preceding ground-truth tokens. Let $q_{\mathrm{int}}$ be the softmax restricted to the integer digit tokens $\{0,1\}$ and $q_j$ the softmax restricted to $\{0,\ldots,9\}$ at fractional position $j$. These are renormalized distributions over the indicated digit tokens; the text loss still uses the full vocabulary. For a coordinate with $K$ fractional digits, define
\begin{align}
 a &= \sum_{j=1}^{K}10^{-j}\sum_{d=0}^{9} d\,q_j(d),\label{eq:coordinate-digits}\\
 s_0 &= \log q_{\mathrm{int}}(0),\qquad
 s_1 = \log q_{\mathrm{int}}(1)+\sum_{j=1}^{K}\log q_j(0),\\
 \pi_1 &= \frac{\exp(s_1)}{\exp(s_0)+\exp(s_1)},\qquad
 \tilde c=(1-\pi_1)a+\pi_1.
\label{eq:soft-coordinate}
\end{align}
The fractional branch $a$ weights each expected digit by its decimal place. The second branch represents the endpoint 1, which permits only zeros after the decimal point. Its weight is calculated in log space. The resulting coordinate lies in $[0,1]$; for $K=0$, it reduces to the probability of the integer token 1. We preserve the annotation's original tokenization and precision, up to six fractional digits.

\paragraph{Coordinate and Box Supervision.}
Four successive estimates form a soft box $\tilde b_k$, paired with the $k$th ground-truth box $b_k$ through their annotation-token positions. For $m>0$ boxes,
\begin{align}
 \mathcal{L}_{\mathrm{L1}} &= \frac{1}{4m}\sum_{k=1}^{m}\|\tilde b_k-b_k\|_1,\\
 \mathcal{L}_{\mathrm{GIoU}} &= \frac{1}{m}\sum_{k=1}^{m}
     \left[1-\mathrm{GIoU}(\tilde b_k,b_k)\right],\\
 \mathrm{GIoU}(A,B) &= \frac{|A\cap B|}{|A\cup B|}
           -\frac{|C|-|A\cup B|}{|C|},
\label{eq:box-geometry}
\end{align}
where $C$ is the smallest axis-aligned rectangle enclosing both boxes~\cite{rezatofighi2019giou}. L1 penalizes normalized corner displacement; the GIoU term also penalizes incomplete overlap and the unoccupied part of the enclosing rectangle. Token positions establish correspondence, so this loss requires no assignment between predicted and annotated boxes. If $m=0$, both geometry terms are zero. Visual-cue coordinates are not included.

\paragraph{Worked Example.}
We use the training annotation $b=(0.735156,0.131944,0.892969,0.304167)$. To make the arithmetic explicit, Figure~\ref{fig:geometry-example} assigns illustrative digit probabilities: 0.91 to each annotated fractional digit and 0.01 to each other digit, with $q_{\mathrm{int}}(0)=0.99$ and $q_{\mathrm{int}}(1)=0.01$. These probabilities illustrate the calculation and are not measured model outputs. For the first fractional digit of $x_{\min}$, the expectation is $0.91\!\times\!7+0.01\!\times\!(45-7)=6.75$, rather than the argmax digit 7. The six decimal-place contributions are 0.675, 0.0315, 0.00495, 0.000135, 0.0000495, and 0.00000585. Their sum is 0.71164035; the endpoint branch changes this by less than $3\times10^{-15}$. Applying the same calculation to all four coordinates yields $\tilde b\approx(0.711640,0.168750,0.853672,0.323750)$.

The four absolute errors sum to 0.1192014, so $\mathcal{L}_{\mathrm{L1}}\approx0.02980035$. The ground-truth and soft-box areas are approximately 0.027179 and 0.022015, respectively. Their intersection has area 0.016049, giving union area $0.027179+0.022015-0.016049\approx0.033145$ and IoU $\approx0.48421149$. The enclosing rectangle has area 0.034780, of which 0.001635 is unused; the unused fraction is approximately 0.04701179. Thus $\mathcal{L}_{\mathrm{GIoU}}\approx1-0.48421149+0.04701179=0.56280030$, and the weighted geometry loss is $2\mathcal{L}_{\mathrm{L1}}+\mathcal{L}_{\mathrm{GIoU}}\approx0.622401$. All calculations use the unrounded coordinates.

These soft coordinates are training estimates under the annotated prefix, not expected coordinates under free-running generation. We neither select argmax digits nor parse generated text inside the geometry loss. Gradients propagate through the digit probabilities and the frozen vocabulary projection into the decoder adapters. The presence head does not predict boxes or receive geometry-loss gradients. At inference, localization is evaluated from the decoder's generated coordinate text.

\paragraph{Joint Objective.}
For one training view, the Full objective is
\begin{equation}
\mathcal L=\mathcal L_{\rm text}+2\mathcal L_{\rm L1}
+\mathcal L_{\rm GIoU}+\mathcal L_{\rm BCE}.
\label{eq:objective-main}
\end{equation}
Within $\mathcal L_{\rm text}$, the shorter structured answer receives token weight 3 and the explanation weight 1. Mean normalized corner error has coefficient 2; GIoU and unweighted BCE each have coefficient 1. These coefficients remain fixed throughout training. The language, geometry, and classification losses update the shared adapters. Only BCE updates the presence head; no gradient passes through the discrete conditioning label. Appendix~\ref{app:implementation} details the loss reductions, parameters, and decoding constraints.

\paragraph{Component Ablations.}
The model without presence conditioning (\emph{No binary guidance} in the result tables) retains the decoder and geometry loss but removes the presence head and label conditioning during training and inference. The Head-only baseline independently trains its adapters and presence head using BCE alone. It predicts image-level presence without generating boxes. Both baselines are trained independently of Full.

\section{Experiments}
\label{sec:protocol}
\label{sec:results}
\subsection{Experimental Setup}
\paragraph{Comparisons.}
We initialize all four configurations from the same pretrained backbone without task-specific adapters. Relative to Full, \emph{No binary guidance} removes the presence head, BCE loss, and label conditioning; \emph{No geometry} removes L1 and GIoU while retaining weighted token cross-entropy, BCE, and label conditioning; \emph{No cue view} replaces each cue-annotated record with a second copy of its image-only counterpart, including the corresponding explanation. All four use concise explanations at seeds 42--44 and five-step reasoning traces at the shared seed, 42. Visual-cue annotations are withheld at test time.

\paragraph{Training and Decoding.}
Each grounding run processes 698 records per epoch for 15 epochs. A microbatch size of one and gradient accumulation over eight microbatches yield 1,320 optimizer steps per run. We freeze the vision backbone and train language LoRA adapters (rank 16, $\alpha=32$, dropout 0.05) using AdamW at learning rate $10^{-4}$. Runs have identical numbers of records and optimizer steps, but may differ in token count and computation. All adapted decoders use the same greedy decoding and answer grammar.

\subsubsection{Evaluation and Checkpoint Selection}
Our primary metric is test detection F1 at IoU 0.75. For each of the 16 runs, we select the earliest of 15 epochs attaining the highest validation detection F1 at IoU 0.75 (240 validation scores; Appendix~\ref{app:ledger}). An earlier analysis evaluated checkpoints selected at IoU 0.50 on the same test set.

Within each image, we find the largest set of one-to-one matches between predicted and ground-truth boxes with IoU $\geq0.75$. Matches are true positives; unmatched predictions and annotations are false positives and false negatives, respectively. We aggregate counts over images and compute $F_1=2\mathrm{TP}/(2\mathrm{TP}+\mathrm{FP}+\mathrm{FN})$ per run. For secondary thresholds, we rematch the same boxes. A nonempty generated list predicts image-level presence. Invalid answers cannot count as correct negatives; all 1,856 test answers from the selected adapted models were valid.

\subsection{Wrong-Way Vehicle Grounding at IoU 0.75}
\begin{table}[t]\centering\small
\setlength{\heavyrulewidth}{.65pt}\setlength{\lightrulewidth}{.5pt}
\setlength{\tabcolsep}{2.4pt}\renewcommand{\arraystretch}{1.03}
\begin{tabular*}{\columnwidth}{@{\extracolsep{\fill}}lrrr@{}}\toprule
& & \multicolumn{2}{c}{Full minus ablation}\\
\cmidrule(l){3-4}
Configuration & F1@0.75 (\%) & $\Delta$ & 95\% interval\\\midrule
Full & $\mathbf{83.57}\pm2.04$ & --- & ---\\
\addlinespace[2pt]
No binary guidance & $73.56\pm4.04$ & $+10.01$ & $[-0.65,20.04]$\\
No geometry & $78.05\pm6.30$ & $+5.52$ & $[-0.90,12.26]$\\
No cue view & $78.68\pm8.14$ & $+4.89$ & $[-2.63,11.83]$\\\bottomrule
\end{tabular*}
\caption{\textbf{Detection F1 on 116 test images.} Values are means $\pm$ sample SD across three seeds with concise supervision. $\Delta$ is Full minus the ablation, in percentage points, with a paired 95\% background-bootstrap interval.}
\label{tab:main}
\end{table}

Among the concise configurations, Full achieves the highest mean detection F1 at IoU 0.75 (83.57\%; Table~\ref{tab:main}). For the frozen backbone, the five-step prompt performs best among the three box-generation prompts, matching 15 of 87 annotated vehicles (26.55\% F1; Table~\ref{tab:frozen-r17}). The direct yes/no prompt classifies all 116 images as normal and is correct only on the 30 normal images (25.86\%).

\begin{table}[t]
\centering\small
\setlength{\heavyrulewidth}{.65pt}\setlength{\lightrulewidth}{.5pt}
\setlength{\tabcolsep}{2.6pt}\renewcommand{\arraystretch}{1.03}
\begin{tabular*}{\columnwidth}{@{\extracolsep{\fill}}lrrr@{}}
\toprule
& & \multicolumn{2}{c}{Vehicle detection}\\
\cmidrule(l){3-4}
Prompt & Acc.\ (\%) & TP/FP/FN & F1@0.75 (\%)\\
\midrule
Direct yes/no (B0) & 25.86 & --- & ---\\
\addlinespace[2pt]
Direct boxes & 31.90 & 1/8/86 & 2.08\\
Five-step + boxes & 43.10 & 15/11/72 & 26.55\\
Concise + boxes & 29.31 & 2/9/85 & 4.08\\
\bottomrule
\end{tabular*}
\par\smallskip\raggedright\footnotesize
B0 requests no coordinates. One concise response reached the token limit; we count it as incorrect for presence and score no predicted box.
\caption{\textbf{Frozen Qwen3-VL on the test split.} All four prompts use the same unadapted checkpoint. Accuracy measures image-level presence on 116 images. Detection counts and F1 use IoU~0.75 and 87 ground-truth boxes.}
\label{tab:frozen-r17}
\end{table}

\begin{figure*}[t]
\centering\includegraphics[width=\textwidth]{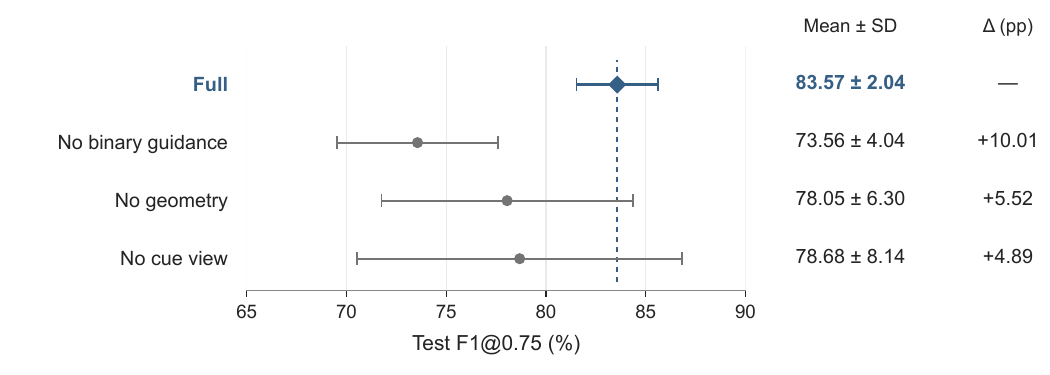}
\caption{\textbf{Contributions of individual components.} Points show mean test F1@0.75 and whiskers show sample standard deviation across seeds 42--44. The dashed line marks Full's mean; $\Delta$ is Full minus each ablation in percentage points (pp). Every run uses its validation F1@0.75-selected epoch and the same 116 test images. Individual runs are reported in Table~\ref{tab:all-runs-r17}.}
\label{fig:component-effects}
\end{figure*}

\paragraph{Paired Comparisons.}
Removing presence conditioning produces the largest mean reduction, 10.01 percentage points; Full exceeds this ablation by at least 8.40 points at each matched seed. This comparison removes the head, its BCE supervision, and its conditioning label together. The cue-view comparison reverses at seed 44: the model without cue annotations scores 84.57\% and Full scores 81.21\% (Table~\ref{tab:all-runs-r17}). We quantify uncertainty across backgrounds using 5,000 bootstrap samples of the 48 test groups. Each sample uses the same resampled groups for every model; we recompute F1 and average the three matched-seed differences. All three 95\% percentile intervals include zero. These intervals condition on the trained models and are unadjusted for multiple comparisons.

\subsection{False Alarms and Missed Vehicles}
We distinguish errors in vehicle presence from errors in the predicted box list (Figure~\ref{fig:error-profile-r15}), following earlier analyses of detector errors \cite{hoiem2012diagnosing,bolya2020tide}. Without geometry loss, the model returns no boxes on 19.8\% of positive images, compared with 5.8\% for Full. Nonempty lists containing unmatched boxes are less frequent (9.7\% vs.\ 12.0\% of positive images). On normal images, the false-alarm rate is 38.9\% without binary guidance and 13.3\% for Full.

\begin{figure*}[!t]
\centering\includegraphics[width=\textwidth]{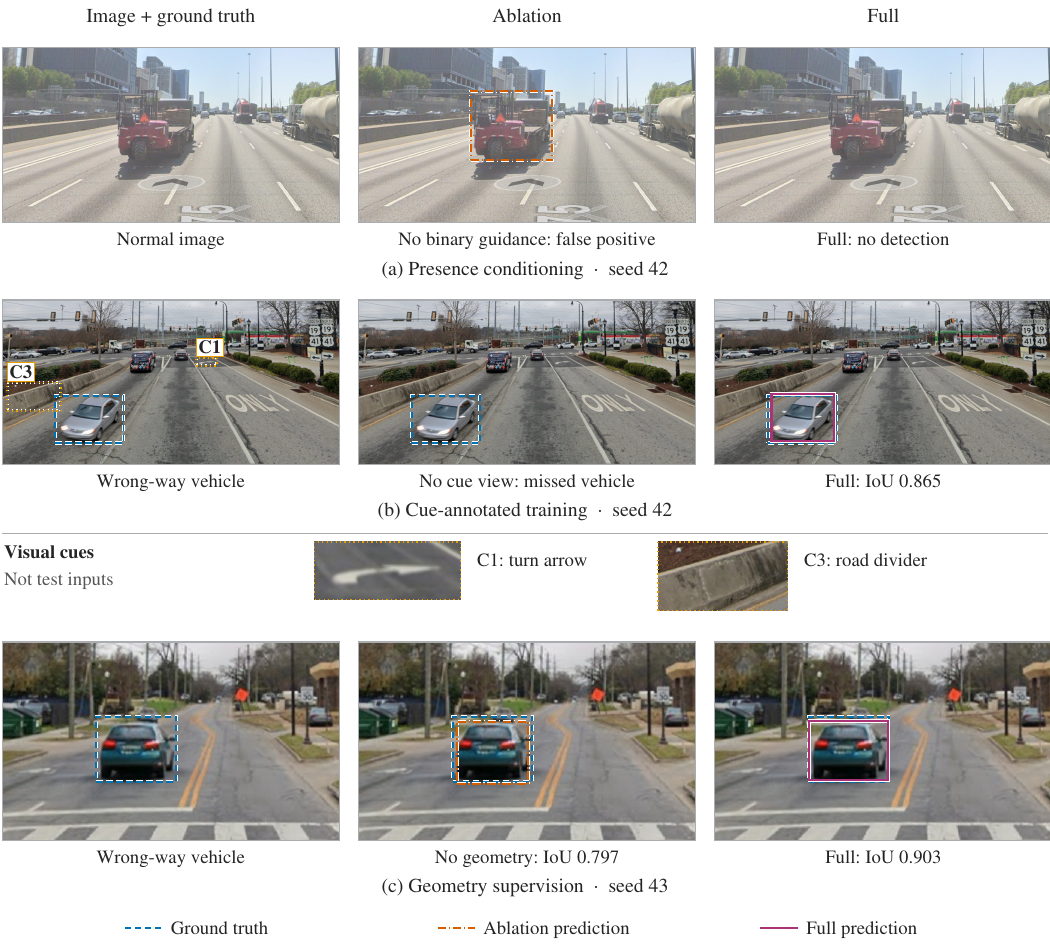}
\caption{\textbf{Matched component comparisons.} (a) Full avoids a false alarm on a normal flatbed truck. (b) Full detects the silver car, whereas No cue view predicts absence and returns an empty box list. Visual-cue guides locate the road divider (C3) and the turn arrow in the neighboring lane (C1); their close-ups show the annotated regions without modifying image pixels. (c) Both models locate the teal hatchback; Full improves IoU from 0.797 to 0.903, with both IoUs above 0.75. Rows (a,b) use seed 42 and row (c) uses seed 43. All checkpoints are selected by validation F1@0.75. Columns share identical crops and scale within each row. Blue dashed, orange dash-dotted, and magenta solid outlines denote ground truth, ablation predictions, and Full predictions; visual cues use dotted yellow outlines. Ground-truth boxes and visual-cue guides are display annotations, not test inputs. Figure~\ref{fig:component-effects} reports aggregate effects, and Table~\ref{tab:case-seeds-r28} gives all three seeds for these images.}
\label{fig:component-cases}
\end{figure*}

\paragraph{Presence Conditioning and False Alarms.}
Box precision at IoU 0.75 is 84.19\% for Full and 70.46\% without binary guidance (Table~\ref{tab:secondary}). The latter generates boxes more frequently in both classes. Its image-level presence recall is 95.74\%, compared with 94.19\% for Full. On the 30 normal images, specificity is 61.11\%, compared with 86.67\% for Full (Table~\ref{tab:presence}).

\paragraph{Geometry and Missed Vehicles.}
Removing the geometry loss reduces mean box recall from 83.14\% to 72.03\%, while precision increases to 85.36\%. The recall difference is largest for the smallest third of annotated vehicles (74.71\% for Full vs.\ 55.17\% without geometry) and smallest for the largest third (91.95\% vs.\ 89.66\%; Appendix~\ref{app:sensitivity}).

\paragraph{Visual-Cue Annotations During Training.}
Replacing each cue-annotated record with its image-only counterpart leaves mean box precision nearly unchanged (83.88\% vs.\ 84.19\% for Full), but lowers recall (75.10\% vs.\ 83.14\%). Results vary by seed: the ablation returns empty lists on 30 of 86 positive images at seed 42 and on only one at seed 44 (Appendix~\ref{app:ledger}).

\subsection{Image-Level Presence and Localization Accuracy}
\begin{table}[t]\centering\small
\setlength{\heavyrulewidth}{.65pt}\setlength{\lightrulewidth}{.5pt}
\setlength{\tabcolsep}{3pt}\renewcommand{\arraystretch}{1.03}
\begin{tabular*}{\columnwidth}{@{\extracolsep{\fill}}lrrr@{}}\toprule
& \multicolumn{2}{c}{Test images} & \\
\cmidrule(lr){2-3}
Baselines correct & Positive & Normal & Full correct\\\midrule
Both & 70 & 18 & 85/88\\
Head-only alone & 3 & 10 & 10/13\\
Unguided alone & 13 & 0 & 13/13\\
Neither & 0 & 2 & 0/2\\\bottomrule
\end{tabular*}
\caption{\textbf{Presence predictions at seed 42.} Rows group all 116 test images by which baselines (Head-only and No binary guidance) classify them correctly. The last column reports the number correctly classified by Full in each group.}
\label{tab:branch-crossover}
\end{table}

At seed 42, Head-only and the decoder without binary guidance each classify 101 of 116 images correctly (87.07\%), but make different errors. Of the 13 images classified correctly only by Head-only, ten are normal; all 13 classified correctly only by the decoder are positive (Table~\ref{tab:branch-crossover}). Head-only trains the adapters and presence head using binary labels alone and selects by validation accuracy. The decoder retains cue-annotated inputs and geometry loss and selects by validation detection F1. The separately trained Full model correctly classifies 10/13 and 13/13 images in these subsets, respectively.

The presence head of concise Full correctly classifies 110, 111 and 102 images at seeds 42--44, yielding 92.82\% mean test accuracy. On the images correctly classified by each head, the decoder's detection F1 is 87.72\%, 87.21\% and 88.74\%, respectively. On the remaining 6, 5 and 14 images, the decoder's generated box list retains the head's incorrect presence decision. At seed 42, it also generates boxes on two normal images correctly classified by the head (Table~\ref{tab:head-only}). Presence accuracy and grounding F1 therefore measure distinct aspects of the task; neither alone establishes that the explanation correctly interprets lane direction and vehicle orientation.

\subsection{Five-Step and Concise Explanations}
\begin{table}[t]\centering\small
\setlength{\heavyrulewidth}{.65pt}\setlength{\lightrulewidth}{.5pt}
\setlength{\tabcolsep}{4pt}\renewcommand{\arraystretch}{1.05}
\begin{tabular*}{\columnwidth}{@{\extracolsep{\fill}}lrr@{}}\toprule
Configuration & Five-step & Concise\\\midrule
Full &75.29&\textbf{84.75}\\
\addlinespace[2pt]
No binary guidance &67.09&\textbf{75.41}\\
No geometry &\textbf{72.73}&71.34\\
No cue view &\textbf{72.39}&69.39\\\bottomrule
\end{tabular*}
\caption{\textbf{Detection F1 by explanation style.} Test F1@0.75 (\%) at the shared seed, 42. Each run uses its own checkpoint selected by validation F1@0.75. Bold marks the higher value in each row.}
\label{tab:style}
\end{table}

At seed 42, concise Full matches 75 of 87 annotated vehicles and five-step Full matches 64. The paired F1 difference before rounding is 9.45 percentage points (95\% background-bootstrap interval $[-1.32,19.49]$). Concise explanations also yield higher F1 without binary guidance, whereas five-step traces yield higher F1 without geometry or cue annotations (Table~\ref{tab:style}). This single-seed comparison changes the prompt and explanation annotations together. Five-step Full follows the requested format on all 116 images. Concise Full generates 9,590 total response tokens versus 28,416 for five-step Full, a 66.25\% reduction (Figure~\ref{fig:style-paired}; Appendix~\ref{sec:rationaleaudit}).

\subsection{Qualitative Component Comparisons}
\label{sec:cases}

Figure~\ref{fig:component-cases} relates the three components to distinct grounding outcomes: presence conditioning avoids a false alarm, visual-cue supervision helps recover a missed vehicle, and geometry supervision improves alignment with the vehicle's extent. Each comparison uses the same image for Full and its corresponding ablation.

\paragraph{Rejecting a False Alarm.}
In Figure~\ref{fig:component-cases}(a), the red flatbed truck faces away from the camera, consistent with its lane's permitted direction. Full predicts no wrong-way vehicle and returns an empty list; the decoder without presence conditioning labels the same truck as wrong-way. This contrast holds at all three seeds. At seed 42, the Full presence head assigns wrong-way probability 0.0069. The difference concerns image-level presence, not box coordinates.

\paragraph{Recovering a Missed Vehicle.}
In Figure~\ref{fig:component-cases}(b), the silver car's visible hood and headlights establish that it faces the camera beside the raised median. At seed 42, Full predicts presence and localizes the car at IoU 0.865. Without cue-annotated training, the head predicts absence and the decoder returns an empty list, describing the car as normal. The models therefore differ in both presence prediction and box generation. Both detect the vehicle at seeds 43 and 44 (Table~\ref{tab:case-seeds-r28}).

\paragraph{Refining Coordinates.}
In Figure~\ref{fig:component-cases}(c), at seed 43, both heads predict presence and both decoders select the same teal hatchback. Full more closely matches the annotated vehicle extent, with IoU 0.903 compared with 0.797 without geometry supervision. Both boxes count as correct detections at IoU 0.75; the difference is localization accuracy. At seed 42, Full detects the vehicle while the no-geometry model returns an empty list. At seed 44, both detect it, with IoU 0.890 for Full and 0.836 for the ablation.

An incorrect presence prediction can also affect grounding. Full misses the wrong-way gray car beside the yellow markings at all three seeds, while the decoder without presence conditioning localizes it at every seed (IoU 0.786--0.809; Table~\ref{tab:paired-guidance-r18}).

\section{Discussion and Limitations}
\paragraph{Road-Safety Relevance.}
The benchmark supports the study of road-safety review systems that link a suspected wrong-way vehicle to the visual cues used to infer lane direction. Single-image assessment complements trajectory-based monitoring when a vehicle's temporal history is unavailable. False alarms can consume reviewer attention, while missed vehicles leave potential hazards undetected. Deployment studies should evaluate these costs, changes in camera viewpoint, and response latency with traffic operators; detection F1 alone does not establish crash reduction.

\paragraph{Presence and Box Generation.}
The presence head supplies an image-level judgment; the decoder must still identify which vehicles conflict with their lanes' permitted directions and generate their boxes. The presence-conditioned model has fewer false alarms but misses some vehicles detected without conditioning (Table~\ref{tab:paired-guidance-r18}). Comparing positive, negative, and absent conditioning labels for the same trained decoder would help distinguish inference-time conditioning from auxiliary classification supervision.

\paragraph{Scope of the Comparisons.}
The geometry ablation measures L1 and GIoU supervision together. The cue-view ablation removes both the cue text in the input and its corresponding description in the explanation annotation. The explanation-style comparison changes both prompts and annotations: concise paragraphs have no prescribed sequence, unlike five-step traces. Further comparisons could include text-loss-only fine-tuning under the same training budget and a dedicated vehicle detector.

\paragraph{Coverage of the Data.}
All 196 publisher-domain images contain wrong-way vehicles, whereas all 80 fixed-camera images show normal traffic. This source--class association persists despite background grouping. Only one test image contains two wrong-way vehicles. External evaluation should include both classes from the same new cameras and verify travel direction using video. Explanation accuracy also needs evaluation: our four-image review found unsupported visual details despite correct predictions (Appendix~\ref{sec:rationaleaudit}).

\section{Conclusion}
WWD-Bench supports single-image wrong-way vehicle grounding with 581 road images, 434 wrong-way vehicle bounding boxes, 1,413 visual cue annotations, and alternative five-step and concise explanation annotations. Its background-disjoint protocol evaluates grounding across distinct known road scenes. Our Qwen3-VL-32B-Thinking baseline combines image-level presence conditioning with cue-annotated training inputs and geometry-aware coordinate supervision, reaching 83.57\% mean test F1@0.75 with concise explanations. Removing presence conditioning increases false alarms; removing cue annotations or geometry supervision reduces mean recall. The dataset, evaluation protocol, and baseline provide a foundation for studying how VLMs relate visual cues, lane direction, and vehicle orientation to a localized WWD judgment.

\FloatBarrier
\clearpage
\appendix
\setcounter{figure}{0}
\setcounter{table}{0}
\setcounter{equation}{0}
\renewcommand{\thefigure}{S\arabic{figure}}
\renewcommand{\thetable}{S\arabic{table}}
\renewcommand{\theequation}{S\arabic{equation}}
\renewcommand{\theHfigure}{appendix.\arabic{figure}}
\renewcommand{\theHtable}{appendix.\arabic{table}}
\renewcommand{\theHequation}{appendix.\arabic{equation}}
\section*{Appendices}
\noindent Table~\ref{tab:design-r17} lists the experimental configurations. The following sections give the annotation and training procedures, results for individual runs, and examples of generated boxes and explanations.
\begin{table*}[t]\centering\small
\setlength{\heavyrulewidth}{.65pt}\setlength{\lightrulewidth}{.5pt}
\setlength{\tabcolsep}{3pt}\renewcommand{\arraystretch}{1.03}
\begin{tabular*}{\linewidth}{@{\extracolsep{\fill}}llrll@{}}\toprule
Evaluation family & Variation & Count & Checkpoint selection & Results\\\midrule
Frozen backbone & Four prompts & 4 & No fitting & Table~\ref{tab:frozen-r17}\\
\addlinespace[2pt]
Concise grounding & Four variants $\times$ three seeds & 12 & Validation detection F1@0.75 & Tables~\ref{tab:main}, \ref{tab:all-runs-r17}\\
Five-step grounding & Four variants, seed 42 & 4 & Validation detection F1@0.75 & Tables~\ref{tab:style}, \ref{tab:all-runs-r17}\\
\addlinespace[2pt]
Standalone presence head & BCE only, seed 42 & 1 & Validation presence accuracy & Tables~\ref{tab:branch-crossover}, \ref{tab:head-only}\\\bottomrule
\end{tabular*}
\caption{\textbf{Experimental configurations and checkpoint selection.} We evaluated all configurations on the same 116 test images. The four frozen-backbone configurations use different prompts with the same model weights.}
\label{tab:design-r17}
\end{table*}

\section{Image Sources, Annotation, and Split Construction}
\label{app:data}
\subsubsection{Image Sources}
Source and class composition are associated in WWD-Bench (Table~\ref{tab:source-strata}). All 196 images linked to publisher domains contain a wrong-way vehicle; all 80 images from the Montreal fixed-camera collection show normal traffic. The legacy collection contains both classes, but its records do not identify which wrong-way examples are synthetic.
\begin{table*}[t]
\centering\small
\setlength{\heavyrulewidth}{.65pt}\setlength{\lightrulewidth}{.5pt}
\setlength{\tabcolsep}{7pt}\renewcommand{\arraystretch}{1.07}
\begin{tabular}{@{}lrrrrr@{}}
\toprule
& \multicolumn{2}{c}{Across splits} & \multicolumn{3}{c}{Images by split}\\
\cmidrule(lr){2-3}\cmidrule(l){4-6}
Recorded stratum & Images & Positive & Train & Val. & Test \\
\midrule
Publisher-domain records &196&196&118&39&39\\
Legacy collection &274&212&164&55&55\\
Montreal fixed-camera collection &80&0&48&16&16\\
Unspecified source field &31&20&19&6&6\\
\midrule
Total &581&428&349&116&116\\
\bottomrule
\end{tabular}
\caption{Source categories in the fixed split. Positive counts refer to images with at least one wrong-way vehicle; the last three columns count all images in each split.}
\label{tab:source-strata}
\end{table*}

\subsubsection{Synthetic Examples and Annotation Tools}
Adobe Express was used to create synthetic wrong-way vehicle examples, and CVAT was used to annotate vehicles and visual cues with bounding boxes. The source annotation scheme distinguishes wrong-way and right-way vehicles from five visual-cue families: WWD-related traffic signs, sign backs, traffic signals, pavement markings, and double solid yellow lines. In the final grounding task, wrong-way vehicle bounding boxes are the detection targets, while visual cue annotations support lane direction inference. The final cue categories and their counts are described below. The CVAT annotations provide spatial supervision for the training records; VLM adaptation follows the procedure in Appendix~\ref{app:implementation}.

\subsubsection{Two Incidents with Documented Video Sources}
The traffic-camera frame from Brazil's BR-277 bears the date 28 July 2025, one day before the publisher posted the footage. At 95 seconds, the collector cropped the full-width camera panel $[0,68,1200,742]$ from a $1200\times810$ frame. The resulting $1200\times674$ image matches the corresponding source pixels. For the incident on Hungary's M30 (May 2025, exact day unknown), the collector retained one uncropped $1920\times1080$ frame at 25 seconds, including the motorway operator's watermark. No other view of that incident enters the collection.

The available records identify the construction tool but not every synthetic image or its individual editing history; the proportion of synthetic examples is therefore unknown. Redistribution rights remain unresolved: permitted uses of 196 images are unconfirmed, 274 lack source and license records, 31 require source and redistribution checks, and 80 have a recorded source license but unconfirmed redistribution rights.

\subsection{Input and Annotation Structure}
\begin{figure*}[t]
\centering
\includegraphics[width=\textwidth]{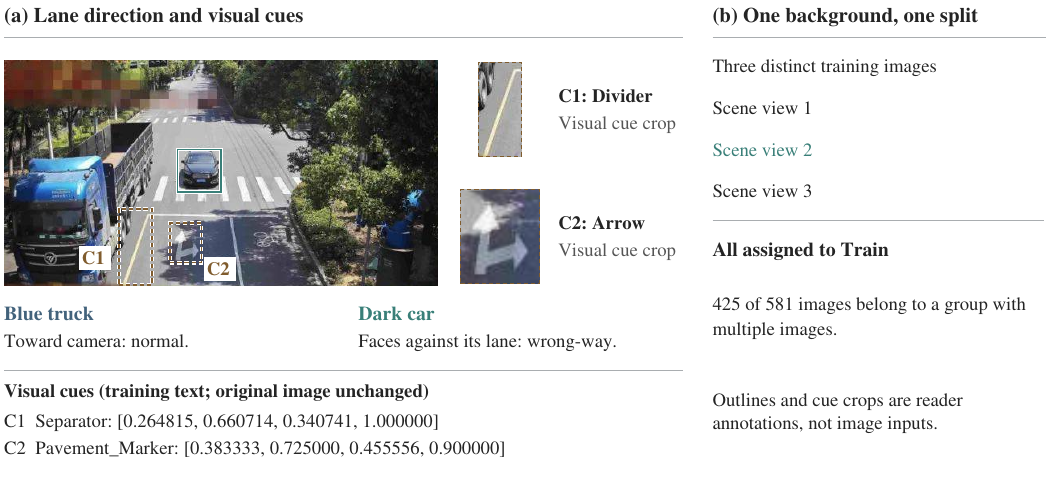}
\caption{\textbf{Lane-specific annotation and background grouping.}
(a) In the training image, both the truck and the car face the camera. A divider (C1) separates their approaches, and a straight-and-right pavement arrow (C2) points away from the camera in the car's lane. Only the car is wrong-way.
The solid outline marks its ground-truth box; dashed outlines and matching close-ups identify C1 and C2.\ 
The cue-annotated prompt supplies the cue names and normalized coordinates as text, as shown below the scene. Overlays and close-ups are reader guides; neither cue box is drawn on the model's input image.
(b) All three images known to share this background belong to the training split.}
\label{fig:scene-evidence}
\end{figure*}

\subsubsection{Vehicle Bounding Boxes and Visual Cue Annotations}
Each image has an annotated presence label and a list of wrong-way vehicle bounding boxes. A box specifies its left, top, right, and bottom edges, normalized by the original image width or height; a normal image has an empty list. Separate annotations provide 1,413 bounding boxes for visual cues. The most frequent cue categories are pavement marking (488), signal (341), double yellow line (226), sign (122), and separator (81); others include sign backs and road dividers. Visual-cue boxes are not vehicle-detection targets. Only six images contain two wrong-way vehicles and none contains more, limiting evaluation of multi-vehicle grounding.

\subsubsection{Explanation Styles}
The five-step reasoning trace identifies visual cues, infers the lane's permitted direction, assigns the vehicle to a lane, identifies its orientation, and compares the two directions to reach a judgment. The concise paragraph describes the relevant vehicles and visual cues without a fixed reasoning sequence. These are alternative explanation annotations, not observations of a model's internal reasoning. Across 698 training records per style, five-step explanations average 176.2 words (range 78--404), compared with 51.2 words (23--107) for concise explanations. Counts include only whitespace-delimited words in the explanation.

\subsubsection{Two Views of Each Training Image}
Both input views use the same image pixels. The cue-annotated view names and locates visual cues through their categories, annotation identifiers, and normalized corner coordinates in the prompt; the image-only view omits this text. Neither input image contains drawn boxes. For concise annotations, removing the opening cue-description sentence from the cue-annotated explanation yields the paired image-only explanation. Both records use the same ground-truth boxes. Each of 349 training images contributes two views, yielding 698 records per epoch. The no-cue ablation repeats the image-only record twice to preserve the number of records and optimizer updates. Validation and test prompts omit visual-cue annotations, class labels, explanation annotations, boxes, and case identifiers.

\subsubsection{Worked Annotation}
\begin{figure*}[t]
\centering
\includegraphics[width=\textwidth]{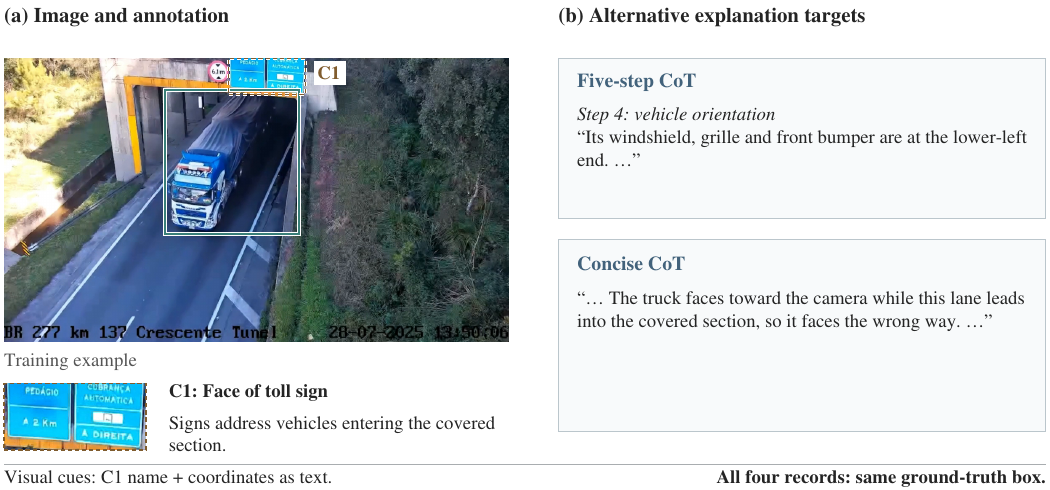}
\caption{\textbf{Alternative explanation annotations for the same toll-approach training image.} (a) The dashed region and close-up show the front-facing toll signs (C1), which address traffic entering the covered section. The solid box marks the truck, the vehicle-detection target. (b) Excerpts from the annotated explanations compare lane direction and vehicle orientation; ellipses mark omitted text. Cue-annotated versions additionally supply C1's name and normalized coordinates as text. All four records share the original image and ground-truth box; overlays and the cue crop are reader guides, not model image inputs.}
\label{fig:supervision}
\end{figure*}

In the toll-approach frame (Figure~\ref{fig:supervision}), toll-approach signs face traffic entering a covered section. The truck's windshield and grille face the camera, away from that entrance. The five-step reasoning trace describes both directions; the concise paragraph identifies the truck and explains the directional conflict. The sign region $[0.445,0,0.5975,0.127596]$ provides the visual cue. Only the truck's ground-truth box, $[0.319167,0.11276,0.584167,0.620178]$, is a vehicle-detection target. In the cue-annotated records, the sign identifier and coordinates appear in step~1 or in the opening sentence.

\subsubsection{Annotation Review}
Model-assisted review covered visual-cue interpretation, lane assignment, vehicle orientation, final judgments, and vehicle bounding boxes, followed by human adjudication of disputed cases. A separate text review compared all 581 concise paragraphs with the approved annotations and produced 39 revisions without reassessing the images. Blinded ratings and the number of independent human raters were not recorded; inter-rater agreement therefore cannot be reported.

\subsubsection{Grouped Assignment}
An integer program assigned each background group to a single split using metadata alone. It targeted a 60/20/20 image split, balanced class, source and scenario, and limited each held-out group to at most 10\% of its split. The largest group contains 47 training images; the largest validation and test groups contain 11 images each. We used seed 20261115 to break assignment ties and seeds 42, 43, and 44 for training. The test set's 86 positives among 116 images reflect the collection's composition, not the prevalence of wrong-way driving in traffic.

Regrouping moved 380 images between splits without changing their annotations. The collection had already been used during development, although all adaptation runs reported here started from the official backbone. The test set therefore measures performance on held-out known background groups within this collection. Unrecorded scene overlap remains possible.

\section{Architecture, Training, and Decoding}
\label{app:implementation}
\subsection{Shared Backbone and Adapter Placement}
\begin{figure*}[t]
\centering
\includegraphics[width=\textwidth]{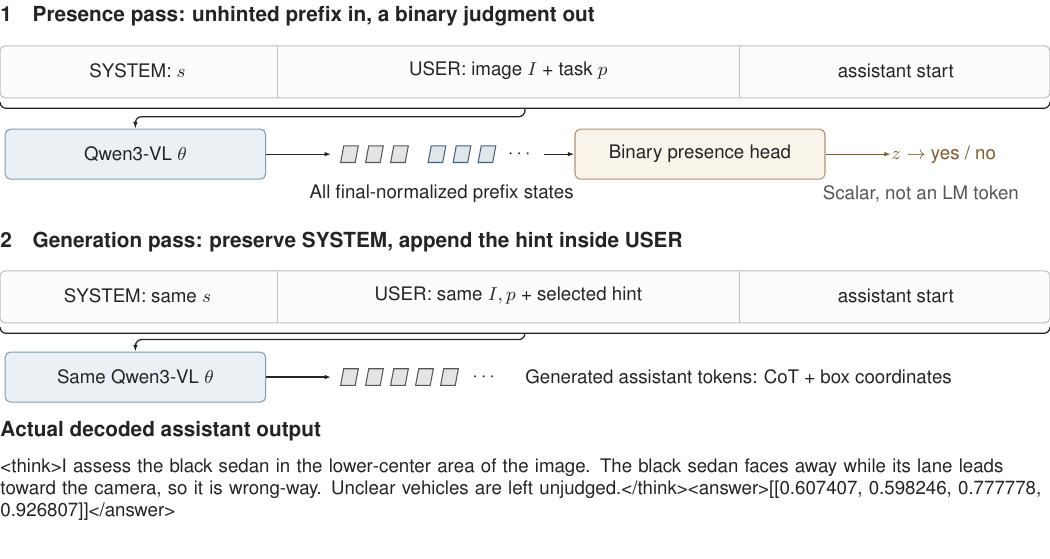}
\caption{\textbf{Token inputs and outputs of the two passes.} The system message precedes the user message containing the image and task instruction. The first pass supplies all prefix hidden states to the binary head, whose scalar logit determines a binary label rather than a generated text token. The corresponding hint is appended only to the second-pass user message. The shared model then generates explanation and box-list tokens. Role and token groups are schematic; neither pass receives human visual-cue annotations at test time.}
\label{fig:decoder-detail}
\end{figure*}
The \href{https://huggingface.co/Qwen/Qwen3-VL-32B-Thinking/blob/7edd10ffd1196091948fb245ff63e406ccb2d4d1/config.json}{Qwen3-VL-32B-Thinking configuration} specifies a 27-block vision encoder of width 1,152 and a 64-block language decoder of width 5,120. The \href{https://github.com/huggingface/transformers/blob/v4.57.6/src/transformers/models/qwen3_vl/modeling_qwen3_vl.py}{Transformers 4.57.6 implementation} places merged visual features at image placeholders and adds three intermediate visual features at those same sequence positions. The decoder uses grouped-query attention (64 query heads, 8 key/value heads) and gated feed-forward layers of width 25,600. We read \texttt{language\_model.norm} after the last decoder block, before the frozen $5120\!\to\!151936$ vocabulary projection.

LoRA adapts the query, key, value, and output projections of attention and the gate, up, and down projections of each decoder feed-forward layer. We keep the vision encoder and mergers frozen. All adapters use rank 16, scale $\alpha/16=2$ ($\alpha=32$), and dropout 0.05. The two passes share these parameters but compute separate hidden states from their respective prompts.

\subsection{Image-Level Presence Head and Decision Rule}
The full learned-query computation is given in Eqs.~\eqref{eq:query-pool}--\eqref{eq:query-readout}. Its input $H\in\mathbb{R}^{L\times5120}$ contains the final normalized language states at all $L$ unpadded prefix positions; no annotated response states are included.
One learned query $q\in\mathbb{R}^{256}$ pools the sequence into an image-level representation using four attention heads. The feed-forward layer has widths $256\!\rightarrow\!512\!\rightarrow\!256$. The classifier uses FP32 arithmetic and no dropout. We initialize its output bias at $\log(0.1/0.9)$ independently of the dataset prevalence and fix the probability threshold at 0.5, so a logit of zero counts as positive.

For each view, the head is supervised by a ground-truth binary label through the loss
\begin{equation}
\mathcal{L}_{\mathrm{BCE}}
=-y\log\sigma(z)-(1-y)\log(1-\sigma(z)).
\label{eq:bce}
\end{equation}
We compute BCE from the logit without class reweighting. This branch requires neither object-to-slot assignments nor a coordinate loss.

\subsection{Training and Inference Inputs}
\label{sec:training-inference-inputs}
Let $p_v$ denote the instructions for training view $v$, including visual-cue annotations only in the cue-annotated view. During the language pass, we append $h(y)$ to the user message. A positive label states that at least one wrong-way vehicle is present and requests its identification; a negative label states that no clear wrong-way vehicle is present. The decoder is then teacher-forced on the annotated explanation $r$ and ground-truth box list $B$. The conditioning sentence contains no coordinates or vehicle identity.

The exact positive hint is: ``Image-level judgment: yes, at least one wrong-way vehicle is present. Use the image and follow the existing reasoning and answer instructions to identify it.'' The exact negative hint is: ``Image-level judgment: no clear wrong-way vehicle is present. Use the image and follow the existing reasoning and answer instructions.'' Either sentence is appended on a new line in the user message; the system message is unchanged.

For classification, we construct a separate prefix from $(I,p_v)$. A constant probe token locates the assistant boundary in the native chat template; we remove the probe and its suffix before computing hidden states. This prefix excludes both the annotated response and the conditioning label in the user message. Masking the annotated response alone would leave the label accessible to the presence head.

At inference, $p_{\mathrm{image}}$ contains the task instruction but no visual-cue annotations:
\begin{align}
 \hat y &= \mathbf{1}\!\left[\sigma\!\left(g_{\phi}(f_{\theta}(I,p_{\mathrm{image}}))\right)\geq0.5\right],\\
 (\hat r,\hat B) &= \mathrm{Decode}_{\theta}\!\left(I,p_{\mathrm{image}},h(\hat y)\right).
\end{align}
Here $f_{\theta}$ returns prefix states without label conditioning, $g_\phi$ is the presence head, and $\mathrm{Decode}_{\theta}$ uses the same adapted backbone and native vocabulary projection. Unlike the ground-truth training label, the predicted label may be incorrect. We retain the decoder's box list even when it contradicts that prediction.

Figure~\ref{fig:decoder-detail} preserves a complete test output from Full trained with concise explanations (seed 42, epoch 11 selected by validation F1@0.75). On this held-out image, the head pools 923 prefix states and predicts presence with probability 0.9995. Conditioned on the positive label, the decoder identifies the black sedan in the lower part of the image and generates the normalized box $(0.607407,0.598246,0.777778,0.926807)$. Its recorded explanation states that the sedan faces away while its lane leads toward the camera, consistent with the visible rear of the sedan and the pavement arrows on its side of the planted divider. The predicted box has an intersection over union (IoU) of 0.935 with the ground-truth box. This test input contains no visual-cue annotations.

\subsection{Language and Geometry Losses}
\label{sec:loss}
\begin{figure*}[t]
\centering
\includegraphics[width=\textwidth]{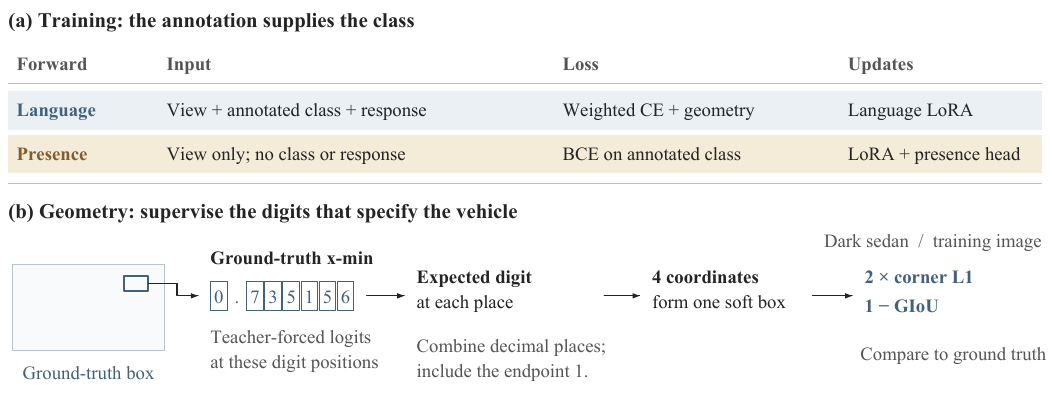}
\caption{\textbf{Training supervision for the presence head and language decoder.} (a) Each view contains the same image and task instruction; the cue-annotated view additionally names and locates visual cues as text. The ground-truth class supervises the head through BCE and conditions the decoder as text. Both branches update the shared language adapters. (b) The dark sedan's ground-truth box in the training image has left edge $x_{\min}=0.735156$. The geometry loss uses the decoder's digit probabilities at ground-truth vehicle-coordinate positions under teacher forcing; visual-cue coordinates are not supervised by this loss.}
\label{fig:method-map}
\end{figure*}

\subsubsection{Answer-Weighted Cross-Entropy}
For the $N$ supervised assistant tokens $t_i$ in a view, the full-vocabulary text objective is
\begin{equation}
\mathcal{L}_{\mathrm{text}}
=-\frac{1}{N}\sum_{i=1}^{N} w_i
  \log p_{\theta}(t_i\mid I,p_v,h(y),t_{<i}).
\label{eq:text-loss}
\end{equation}
Prompt positions are excluded. The explanation receives unit token weight; the region beginning at the opening \texttt{<answer>} tag and extending through the supervised suffix receives weight 3. If a token crosses the boundary, $w_i=1+2\rho_i$, where $\rho_i$ is its fraction of bytes in the answer region. Dividing by $N$, rather than by $\sum_i w_i$, increases the contribution of the shorter answer without dropping explanation supervision. CE supervises punctuation, box count, and digit identity as tokens; there is no separate formatting loss.

\subsubsection{Geometry Implementation}
Main Eqs.~\eqref{eq:coordinate-digits}--\eqref{eq:box-geometry} define the differentiable coordinate estimate and box losses. Only digit positions in the ground-truth vehicle box list contribute (Figure~\ref{fig:method-map}b). We retain each coordinate's original tokenization and precision, up to six decimal places. Loss arithmetic uses FP32, and the endpoint mixture is computed in log space. Gradients propagate through the digit probabilities, not through an argmax or parsed box generated at inference.

Each digit distribution is conditioned on preceding annotation tokens. The resulting estimate is therefore a teacher-forced surrogate at a known coordinate position, not the expected coordinate under free decoding. The geometry terms do not supervise additional generated boxes or changes in response length. When the ground-truth list is empty, both terms are zero; CE still supervises the empty list and BCE the negative label.

We clip intersection and predicted side lengths at zero and use $10^{-9}$ as the lower bound on the union and enclosure denominators. We do not sort reversed corners: L1 compares each coordinate with its corresponding annotated corner. The answer grammar enforces valid boxes during decoding.

\subsubsection{Objective Coefficients}
The Full objective for one training view is
\begin{equation}
\mathcal{L}=\mathcal{L}_{\mathrm{text}}
 +2\mathcal{L}_{\mathrm{L1}}+\mathcal{L}_{\mathrm{GIoU}}
 +\mathcal{L}_{\mathrm{BCE}}.
\label{eq:full-loss}
\end{equation}
Table~\ref{tab:loss-weights} lists the normalization for each term. The coefficient 2 applies to mean absolute corner error after averaging over coordinates. The answer-token weight, by contrast, applies within the text loss before averaging over tokens. The geometry ablation removes L1 and GIoU together.

\begin{table*}[t]
\centering\small
\setlength{\heavyrulewidth}{.65pt}\setlength{\lightrulewidth}{.5pt}
\setlength{\tabcolsep}{6pt}\renewcommand{\arraystretch}{1.05}
\begin{tabular}{@{}l r >{\raggedright\arraybackslash}p{0.64\linewidth}@{}}
\toprule
Objective & Outer weight & Normalization and supervision \\
\midrule
Assistant CE & 1 & Mean over $N$ assistant tokens; explanation weight 1, answer and suffix weight 3. \\
Soft L1 & 2 & Mean over $4m$ normalized coordinates in the ground-truth boxes; zero if $m=0$. \\
Soft GIoU & 1 & Mean over $m$ ground-truth boxes; zero if $m=0$. \\
\addlinespace[2pt]
Binary BCE & 1 & One unweighted ground-truth label for the presence head and shared adapters. \\
\bottomrule
\end{tabular}
\caption{Loss coefficients and reductions for one training view. The token weights in CE apply before its reduction.}
\label{tab:loss-weights}
\end{table*}

\subsection{Optimization and Decoding Protocol}
For each Full training record, we backpropagate the language and geometry losses from the pass conditioned on the ground-truth label, release its computation graph, then backpropagate BCE from the classification pass without label conditioning. Both passes update the shared adapters; only BCE updates the presence head. The classification pass preserves the surrounding random-number state. We accumulate gradients over eight records per optimizer update and retain the final partial window.

Each epoch contains 698 records from 349 distinct images. All configurations in Table~\ref{tab:controls} use 15 epochs, microbatch size 1, and AdamW with constant learning rate $10^{-4}$, no warmup, $(\beta_1,\beta_2)=(0.9,0.95)$, $\epsilon=10^{-8}$, weight decay 0.1, and gradient-norm clipping at 1.0. Backbone computation uses BF16; the presence head and loss arithmetic at supervised positions use FP32. We use non-reentrant gradient checkpointing and cap the training sequence at 5,120 tokens, including at most 4,608 image tokens.

At inference we decode one image at a time, greedily (no sampling; temperature setting 0), for at most 4,096 new tokens. After the explanation ends, a common answer grammar permits an empty list or up to 16 distinct normalized boxes, with positive widths and heights and up to six fractional digits per coordinate. The grammar restricts legal continuations but supplies neither the number nor the positions of wrong-way vehicles. Strict evaluation checks stopping status, decoder errors or fallbacks, and answer validity. There is no annotation-based retry or substitution.

\subsubsection{Interpretation of the Ablations}
The configuration without binary guidance removes both presence supervision and label conditioning during training and inference (Table~\ref{tab:controls}); this comparison measures their combined effect. The geometry ablation retains token-level supervision for coordinates. The no-cue configuration repeats the complete image-only record, including its explanation, to preserve the number of records and optimizer updates. The explanation-style comparison changes the instructions, explanation content, and response length as well as the headings.

\begin{table*}[t]
\centering\small
\setlength{\heavyrulewidth}{.65pt}\setlength{\lightrulewidth}{.5pt}
\setlength{\tabcolsep}{6pt}\renewcommand{\arraystretch}{1.07}
\begin{tabular}{@{}lllll@{}}\toprule
Arm & Training views & LM losses & Head & Label (train / test)\\\midrule
Full & Paired & Weighted CE + L1 + GIoU & BCE & Ground truth / predicted\\
\addlinespace[2pt]
No binary guidance & Paired & Weighted CE + L1 + GIoU & None & None / none\\
No geometry & Paired & Weighted CE & BCE & Ground truth / predicted\\
No cue view & Repeated & Weighted CE + L1 + GIoU & BCE & Ground truth / predicted\\\bottomrule
\end{tabular}
\caption{Grounding configurations for each explanation style. All four use the same ground-truth boxes. Paired views contain one cue-annotated and one image-only input per image; repeated views contain two image-only inputs.}
\label{tab:controls}
\end{table*}

\section{Checkpoint Selection and Software Versions}
\label{app:ledger}
\begin{table*}[t]\centering\small
\setlength{\heavyrulewidth}{.65pt}\setlength{\lightrulewidth}{.5pt}
\setlength{\tabcolsep}{4pt}\renewcommand{\arraystretch}{1.02}
\begin{tabular*}{\linewidth}{@{\extracolsep{\fill}}lr@{\hspace{.9em}}rr@{\hspace{.9em}}r@{\hspace{.9em}}rrr@{\hspace{.9em}}rrr@{}}\toprule
& & \multicolumn{2}{c}{Selection} & \multicolumn{1}{c}{Presence} & \multicolumn{6}{c}{Test detection at IoU 0.75}\\
\cmidrule(lr){3-4}\cmidrule(lr){5-5}\cmidrule(l){6-11}
Arm & Seed & Epoch & Val. & Acc. & P & R & F1 & TP & FP & FN\\\midrule
\multicolumn{11}{@{}l}{\textit{Concise supervision}}\\[1pt]
Full & 42 & 11 & 79.10 & 93.10 & 83.33 & 86.21 & 84.75 & 75 & 15 & 12 \\
 & 43 & 4 & 77.53 & 95.69 & 83.33 & 86.21 & 84.75 & 75 & 15 & 12 \\
 & 44 & 2 & 82.84 & 87.93 & 85.90 & 77.01 & 81.21 & 67 & 11 & 20 \\
\addlinespace[3pt]
No binary guidance & 42 & 15 & 72.41 & 87.07 & 71.88 & 79.31 & 75.41 & 69 & 27 & 18 \\
 & 43 & 8 & 72.51 & 85.34 & 71.72 & 81.61 & 76.34 & 71 & 28 & 16 \\
 & 44 & 12 & 72.96 & 87.93 & 67.78 & 70.11 & 68.93 & 61 & 29 & 26 \\
\addlinespace[3pt]
No geometry & 42 & 1 & 78.36 & 76.72 & 80.00 & 64.37 & 71.34 & 56 & 14 & 31 \\
 & 43 & 5 & 80.46 & 89.66 & 87.50 & 80.46 & 83.83 & 70 & 10 & 17 \\
 & 44 & 4 & 79.07 & 82.76 & 88.57 & 71.26 & 78.98 & 62 & 8 & 25 \\
\addlinespace[3pt]
No cue view & 42 & 7 & 77.38 & 72.41 & 85.00 & 58.62 & 69.39 & 51 & 9 & 36 \\
 & 43 & 10 & 82.29 & 94.83 & 82.56 & 81.61 & 82.08 & 71 & 15 & 16 \\
 & 44 & 6 & 80.68 & 96.55 & 84.09 & 85.06 & 84.57 & 74 & 14 & 13 \\
\midrule
\multicolumn{11}{@{}l}{\textit{Five-step supervision}}\\[1pt]
Full & 42 & 14 & 75.14 & 90.52 & 77.11 & 73.56 & 75.29 & 64 & 19 & 23 \\
No binary guidance & 42 & 13 & 68.71 & 75.00 & 74.65 & 60.92 & 67.09 & 53 & 18 & 34 \\
No geometry & 42 & 9 & 77.58 & 85.34 & 76.92 & 68.97 & 72.73 & 60 & 18 & 27 \\
No cue view & 42 & 12 & 74.85 & 82.76 & 77.63 & 67.82 & 72.39 & 59 & 17 & 28 \\
\bottomrule\end{tabular*}
\caption{The 16 selected grounding checkpoints. Val.\ is validation detection F1@0.75; Acc.\ is test image-level presence accuracy from the generated list. P, R and F1 denote test box precision, recall and F1, computed from the displayed counts at IoU 0.75. Percentages are rounded for display.}
\label{tab:all-runs-r17}
\end{table*}

\begin{figure*}[t]\centering\includegraphics[width=\textwidth]{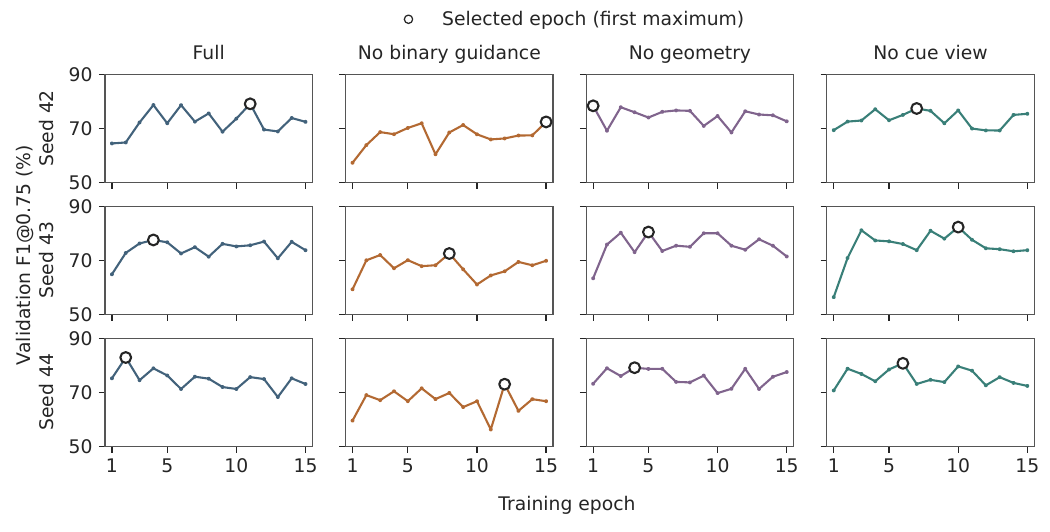}
\caption{\textbf{Validation F1@0.75 by training epoch.} Each curve represents one seed. Circles mark the first epoch at which that run reached its maximum.}
\label{fig:valcurve}\end{figure*}
Across 15 epochs on the same 116 validation images, concise Full first reached its highest F1@0.75 at epochs 11, 4 and 2 for seeds 42, 43 and 44, respectively (Figure~\ref{fig:valcurve}). Table~\ref{tab:all-runs-r17} lists the selected epochs for all 12 concise and four five-step runs. Bootstrap intervals over test backgrounds keep these checkpoint choices fixed.

We used backbone revision \path{7edd10ffd1196091948fb245ff63e406ccb2d4d1} with Python 3.11.15, PyTorch 2.6.0+cu124, Transformers 4.57.6, ms-swift 4.4.1 and PEFT 0.19.1. The language adapters contain 134,217,728 trainable parameters; the presence head adds 1,848,833.

\subsection{Ablation Differences Across Training Seeds and Test Backgrounds}
\begin{figure*}[t]
\centering
\includegraphics[width=\textwidth]{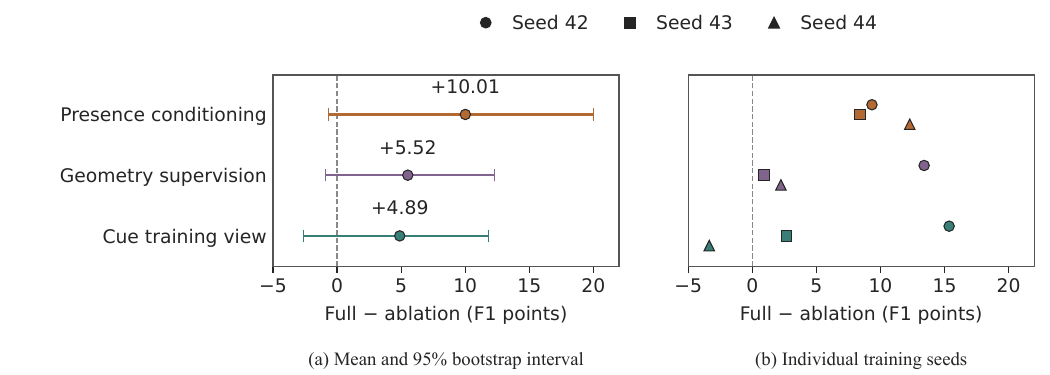}
\caption{\textbf{Component ablations across matched seeds.} Both panels show test F1 at IoU 0.75 for concise Full minus the corresponding ablation, in percentage points. Each run uses its own validation-selected checkpoint.
(a) Dots give the mean difference over three seeds; bars are paired 95\% percentile intervals from 5,000 resamples of the 48 test backgrounds.
(b) Markers give the difference at each training seed on the same horizontal scale.}
\label{fig:effects-r14}
\end{figure*}
Full exceeds the unguided model by at least 8.40 percentage points at every seed (Figure~\ref{fig:effects-r14}). The difference ranges from 0.91 to 13.41 points for geometry loss and from $-3.36$ to $+15.36$ points for cue-annotated views. The head-and-conditioning ablation has the largest mean difference and the narrowest range across the three seeds.

\section{Sensitivity to IoU Threshold and Vehicle Size}
\label{app:sensitivity}
\begin{table*}[t]\centering\small
\setlength{\heavyrulewidth}{.65pt}\setlength{\lightrulewidth}{.5pt}
\setlength{\tabcolsep}{7pt}\renewcommand{\arraystretch}{1.05}
\begin{tabular}{@{}lrrrr@{}}\toprule
& \multicolumn{2}{c}{Detection at IoU 0.75} & Detection & Image presence \\
\cmidrule(lr){2-3}\cmidrule(lr){4-4}\cmidrule(l){5-5}
Configuration & Precision & Recall & F1@0.50 & Accuracy\\\midrule
Full & 84.19 & 83.14 & 89.70 & 92.24\\
\addlinespace[2pt]
No binary guidance & 70.46 & 77.01 & 87.54 & 86.78\\
No geometry & 85.36 & 72.03 & 80.92 & 83.05\\
No cue view & 83.88 & 75.10 & 87.01 & 87.93\\\bottomrule
\end{tabular}
\caption{\textbf{Secondary test metrics for the concise ablations.} Percentages are means over the same three validation-selected checkpoints per configuration as Table~\ref{tab:main}. Accuracy evaluates image-level presence, not box overlap.}
\label{tab:secondary}
\end{table*}
\begin{figure*}[t]\centering\includegraphics[width=\textwidth]{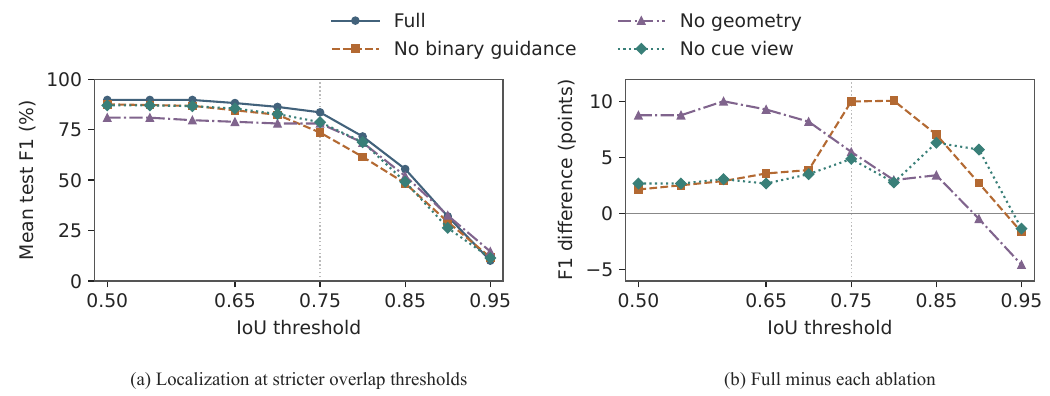}
\caption{\textbf{Sensitivity to box overlap.} (a) Mean test F1 over three seeds. (b) Full minus each ablation in percentage points. The vertical guide marks IoU 0.75; the horizontal zero line in (b) marks a tie. Predictions are held fixed as the threshold changes.}
\label{fig:iousweep}\end{figure*}
Full's mean F1 falls from 89.70\% at IoU 0.50 to 83.57\% at 0.75 and 32.03\% at 0.90 (Figure~\ref{fig:iousweep}). At 0.95 the ranking reverses: the model without geometry supervision scores 14.63\%, against 10.09\% for Full.

To examine vehicle size, we rank the 87 ground-truth boxes by image-relative area and divide them into thirds of 29. Their areas span 0.061--0.562\%, 0.568--2.608\% and 2.815--16.687\% of the image. These are empirical test-set groups, not COCO size categories. We match boxes within each image, then count matched annotations in each group to compute recall. Unmatched predictions have no ground-truth vehicle size and therefore cannot be assigned to a group for precision or F1.
\begin{table*}[t]\centering\small
\setlength{\heavyrulewidth}{.65pt}\setlength{\lightrulewidth}{.5pt}
\setlength{\tabcolsep}{9pt}\renewcommand{\arraystretch}{1.07}
\begin{tabular}{@{}lrrr@{}}\toprule
& \multicolumn{3}{c}{Vehicle-area tertile}\\
\cmidrule(l){2-4}
Arm & Smallest 29 & Middle 29 & Largest 29\\\midrule
Full & 74.71 & 82.76 & 91.95 \\
No binary guidance & 60.92 & 80.46 & 89.66 \\
No geometry & 55.17 & 71.26 & 89.66 \\
No cue view & 58.62 & 71.26 & 95.40 \\
\bottomrule\end{tabular}
\caption{Test recall@0.75 per vehicle-area tertile (\%), averaged over seeds 42--44.}\label{tab:size-r17}
\end{table*}
Full's recall exceeds that of the model without geometry supervision by 19.54 points for the smallest third and 2.30 points for the largest (Table~\ref{tab:size-r17}; differences use unrounded rates). Size may covary with camera, source or scene complexity.

\section{Test Errors by Image Source}
\label{app:source}
\begin{table*}[t]\centering\small
\setlength{\heavyrulewidth}{.65pt}\setlength{\lightrulewidth}{.5pt}
\setlength{\tabcolsep}{7pt}\renewcommand{\arraystretch}{1.05}
\begin{tabular}{@{}lrrrr@{}}\toprule
& & \multicolumn{3}{c}{Box counts (TP/FP/FN)}\\
\cmidrule(l){3-5}
Stratum & Composition & Seed 42 & Seed 43 & Seed 44\\\midrule
Publisher domains &39/0&37/2/2&34/5/5&35/4/4\\
Legacy collection &42/13&33/11/10&36/10/7&29/5/14\\
Montreal fixed-camera collection &0/16&0/2/0&0/0/0&0/0/0\\
Unspecified &5/1&5/0/0&5/0/0&3/2/2\\\bottomrule\end{tabular}
\caption{Concise Full at test IoU 0.75, by recorded provenance. Entries are TP/FP/FN. Composition is positive/normal images, not box counts. The legacy stratum contains the test image containing two wrong-way vehicles.}\label{tab:source-r17}
\end{table*}
Full produces two, zero and zero image-level false alarms among the 16 normal fixed-camera images at seeds 42, 43 and 44, respectively. Among the 13 normal legacy images, the corresponding counts are four, three and three. Table~\ref{tab:source-r17} reports box-level errors: an unmatched prediction on a positive image can coincide with a missed annotated vehicle. Specificity is undefined for the all-positive publisher group; detection F1 is undefined when a group has neither annotated nor predicted boxes.

\section{Matched Cases and Exact Box Coordinates}
\label{app:casecoords}
\begin{figure*}[t]\centering
\includegraphics[width=\textwidth]{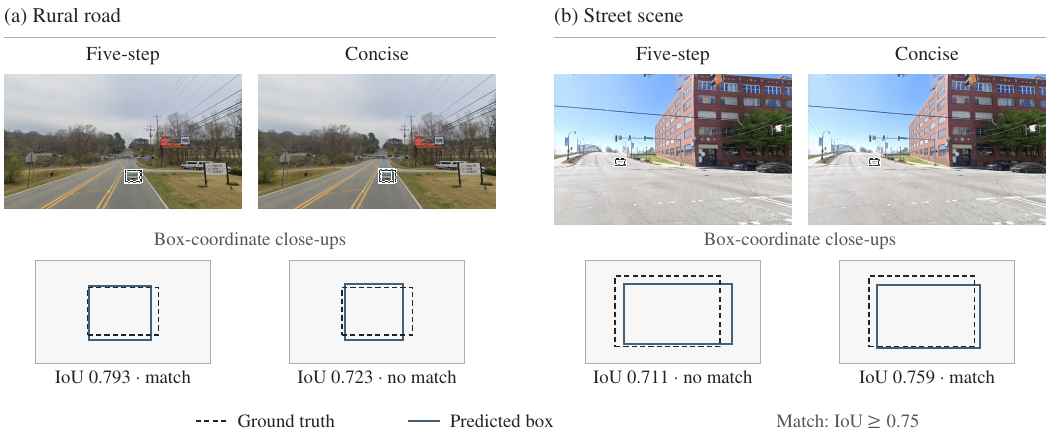}
\caption{\textbf{Box predictions from the two explanation styles.} At seed 42 both Full heads predict presence and both decoders return one box per image. Only five-step meets IoU 0.75 on the rural road (a), and only concise meets it in the street scene (b). The upper row shows the original frames; the lower row shows coordinate-only close-ups of the same region within each pair. Dashed lines show the ground-truth box; solid lines show the prediction. We compute IoU in the original frame.}
\label{fig:paired-cases-r16}
\end{figure*}

We examine five test images at seed 42. Table~\ref{tab:diagnostic-boxes} lists ground-truth boxes and concise Full predictions in coordinates normalized to the original image. Table~\ref{tab:crosscase-r17} compares configurations on these images. Cases A--E show, respectively, a motorway truck, a silver car on a rural road, a curbside bus, a gray car beside yellow markings, and two vehicles on a curve. Figure~\ref{fig:paired-cases-r16} shows case B.

\begin{figure*}[t]
\centering\includegraphics[width=\textwidth]{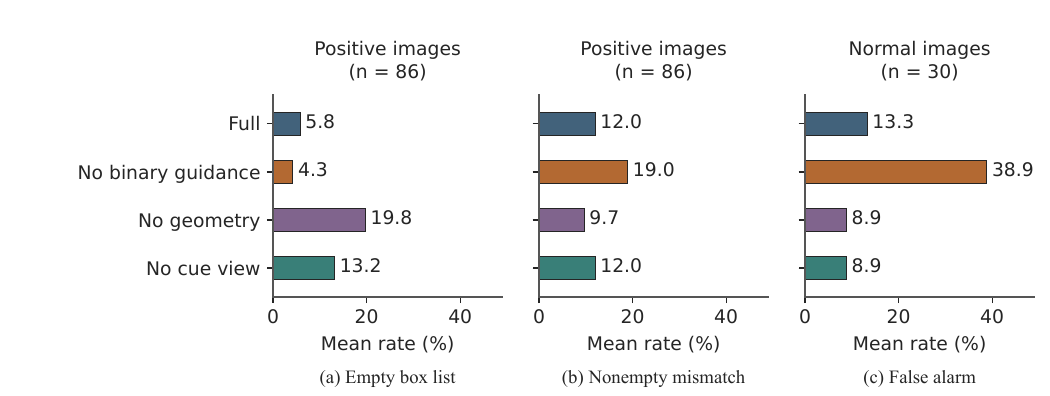}
\caption{\textbf{Image-level errors by class.} For positive images, the two rates count empty lists and nonempty lists with at least one unmatched predicted or ground-truth box at IoU 0.75. The remaining positive images have fully matched box lists. For normal images, any nonempty list is a false alarm. Rates are percentages within each class, averaged over seeds 42, 43 and 44 for each model with concise supervision.}
\label{fig:error-profile-r15}
\end{figure*}

\begin{table*}[t]
\centering\small
\setlength{\heavyrulewidth}{.65pt}\setlength{\lightrulewidth}{.5pt}
\setlength{\tabcolsep}{6pt}\renewcommand{\arraystretch}{1.03}
\begin{tabular}{@{}llrrr@{\hspace{.45em}}r@{\hspace{.45em}}ll@{}}
\toprule
Component & Image & Seed & \multicolumn{2}{c}{Selected epoch} & & \multicolumn{2}{c}{Test-image output}\\
\cmidrule(lr){4-5}\cmidrule(l){7-8}
& & & Full & Ablation & & Full & Ablation\\\midrule
Presence guidance & Red flatbed &42&11&15&&Correct empty&False alarm\\
& &43&4&8&&Correct empty&False alarm\\
& &44&2&12&&Correct empty&False alarm\\
\addlinespace[3pt]
Cue training & Silver car &42&11&7&&IoU 0.865&Empty list\\
& &43&4&10&&IoU 0.849&IoU 0.870\\
& &44&2&6&&IoU 0.844&IoU 0.841\\
\addlinespace[3pt]
Geometry loss & Teal hatchback &42&11&1&&IoU 0.852&Empty list\\
& &43&4&5&&IoU 0.903&IoU 0.797\\
& &44&2&4&&IoU 0.890&IoU 0.836\\\bottomrule
\end{tabular}
\caption{\textbf{All seeds for the selected component examples.} Epochs maximize validation detection F1@0.75, independently for each run. IoU compares each prediction with the corresponding ground-truth box. An empty list for the silver car or teal hatchback is a missed wrong-way vehicle. The normal flatbed-truck image has no ground-truth box, so its outcome is reported as a correct empty list or false alarm rather than an IoU. Main Figure~\ref{fig:component-cases} visualizes seeds 42, 42 and 43, respectively.}
\label{tab:case-seeds-r28}
\end{table*}

\paragraph{Generated Explanations in the Component Examples.}
For the red flatbed truck at seed 42, Full states, ``The nearby red flatbed truck faces away, as its lane allows, and is normal.'' The unguided decoder instead states that the truck faces against its lane. For the silver car at seed 42, Full states, ``The silver car faces against its incoming lane and is wrong-way.'' The no-cue model states, ``The silver car faces toward the camera, as its lane allows, and is normal.'' Their presence heads predict yes and no, respectively; the displayed comparison therefore includes both the presence decision and the decoder output. The raised median described in the main text is visible scene context and part of the visual-cue annotation, rather than a cue explicitly named in these generated sentences. For the teal hatchback at seed 43, both outputs identify the blue car as wrong-way. The no-geometry model states, ``The blue car faces away where traffic should face toward the camera, so it is wrong-way.'' Full agrees on the wrong-way judgment and generates the box with greater overlap. Both detections exceed IoU 0.75.

\subsubsection{Errors in the Seed-42 Concise Full Predictions}
In case B, the predicted vehicle bounding box has IoU 0.723. It is a match at IoU 0.50 but contributes one false positive and one false negative at IoU 0.75. In case C, the head correctly predicts absence, but the decoder reverses the bus's permitted lane direction in its explanation and generates a false-positive box. In case D, both the head and decoder miss the wrong-way vehicle. In case E, the model generates one box for two vehicles: its IoU is 0.766 with one ground-truth box and 0.029 with the other, leaving the second vehicle unmatched.

\begin{table*}[t]
\centering\small
\setlength{\heavyrulewidth}{.65pt}\setlength{\lightrulewidth}{.5pt}
\setlength{\tabcolsep}{7pt}\renewcommand{\arraystretch}{1.05}
\begin{tabular}{@{}l l@{\hspace{2em}}l@{}}
\toprule
Case & Ground truth & Prediction\\
\midrule
A &(0.509896, 0.420370, 0.573438, 0.573148)&(0.507031, 0.419643, 0.574219, 0.577679)\\
B &(0.5093, 0.7176, 0.5762, 0.7979)&(0.5123, 0.7118, 0.5676, 0.8060)\\
C &Empty &(0.087963, 0.272222, 0.301869, 0.519444)\\
D &(0.5239, 0.7450, 0.6204, 0.8784)&Empty\\
\addlinespace[2pt]
E, vehicle 1 &(0.2221, 0.5827, 0.3354, 0.7465)&(0.2185, 0.5926, 0.3329, 0.7241)\\
E, vehicle 2 &(0.3068, 0.5329, 0.3744, 0.6146)&No additional prediction\\
\bottomrule
\end{tabular}
\caption{Ground-truth and predicted bounding boxes in normalized $(x_{\min},y_{\min},x_{\max},y_{\max})$ coordinates. Empty denotes an empty box list.}
\label{tab:diagnostic-boxes}
\end{table*}

\begin{table*}[t]\centering\small
\setlength{\heavyrulewidth}{.65pt}\setlength{\lightrulewidth}{.5pt}
\setlength{\tabcolsep}{7pt}\renewcommand{\arraystretch}{1.05}
\begin{tabular}{@{}lrrrr@{\hspace{1.8em}}r@{}}\toprule
& \multicolumn{4}{c}{Concise supervision} & \\
\cmidrule(lr){2-5}
Image & Full & No binary guidance & No geometry & No cue view & Five-step Full\\\midrule
A & 1/0/0 & 1/0/0 & 1/0/0 & 1/0/0 & 1/0/0 \\
B & 0/1/1 & 0/1/1 & 1/0/0 & 0/0/1 & 1/0/0 \\
C & 0/1/0 & 0/1/0 & 0/0/0 & 0/0/0 & 0/0/0 \\
D & 0/0/1 & 1/0/0 & 1/0/0 & 0/0/1 & 0/0/1 \\
E & 1/0/1 & 1/0/1 & 1/0/1 & 1/1/1 & 0/1/2 \\
\bottomrule\end{tabular}
\caption{Detection counts (TP/FP/FN) at IoU 0.75 for five configurations at seed 42. All models except five-step Full use concise supervision. All-zero counts indicate a correct empty list on a normal image.}\label{tab:crosscase-r17}
\end{table*}
All five configurations match the wrong-way vehicle in case A (Table~\ref{tab:crosscase-r17}). Case E is the only test image with two wrong-way vehicles. At seed 42, concise Full matches one of them; five-step Full returns a single box that matches neither. Concise Full matches both vehicles at seed 43 and one at seed 44.

\begin{table*}[t]\centering\small
\setlength{\heavyrulewidth}{.65pt}\setlength{\lightrulewidth}{.5pt}
\setlength{\tabcolsep}{7pt}\renewcommand{\arraystretch}{1.05}
\begin{tabular}{@{}llccc@{}}\toprule
& & \multicolumn{3}{c}{Output by training seed}\\
\cmidrule(l){3-5}
Image (annotation) & Configuration & Seed 42 & Seed 43 & Seed 44\\\midrule
SUV scene (normal) & Full & Empty & Empty & Empty\\
 & No binary guidance & 1 false box & 1 false box & 1 false box\\
\addlinespace
Case D (one WWD vehicle) & Full & Empty & Empty & Empty\\
 & No binary guidance & 0.786 & 0.804 & 0.809\\\bottomrule
\end{tabular}
\caption{\textbf{A false alarm avoided and a vehicle missed with binary guidance.} Empty indicates no generated box. For the positive image (case D), values give the IoU between the predicted and ground-truth boxes.}
\label{tab:paired-guidance-r18}
\end{table*}
We selected the normal SUV scene and case D because the difference between models recurs at all three seeds (Table~\ref{tab:paired-guidance-r18}). Full's presence head predicts absence on both images and its decoder generates an empty list: a correct prediction in the SUV scene and a missed vehicle in case D. The model without binary guidance generates a vehicle bounding box in both images.

\section{Image-Level Presence and Head Calibration}
\label{app:calibration}
\subsection{Standalone Classification and Joint Grounding}
\begin{table*}[t]\centering\small
\setlength{\heavyrulewidth}{.65pt}\setlength{\lightrulewidth}{.5pt}
\setlength{\tabcolsep}{5pt}\renewcommand{\arraystretch}{1.05}
\begin{tabular}{@{}lrrrrrr@{}}\toprule
& & \multicolumn{4}{c}{Image-level presence} & Detection\\
\cmidrule(lr){3-6}\cmidrule(l){7-7}
Model / readout & Epoch & FP & FN & Accuracy (\%) & Positive F1 (\%) & Box F1@0.75 (\%)\\\midrule
Head-only (BCE) & 3 & 2 & 13 & 87.07 & 90.68 & ---\\
No binary guidance / generated & 15 & 12 & 3 & 87.07 & 91.71 & 75.41\\
\addlinespace[2pt]
Full / first-pass head & 11 & 4 & 2 & 94.83 & 96.55 & ---\\
Full / generated & 11 & 6 & 2 & 93.10 & 95.45 & 84.75\\\bottomrule
\end{tabular}
\caption{\textbf{Image-level classification and vehicle detection on 116 test images (seed 42).} FP, FN, accuracy, and positive-class F1 measure image-level presence. Box F1 requires a generated box list; dashes mark classifier-only readouts. Both Full rows use the same checkpoint.}
\label{tab:head-only}
\end{table*}
The standalone classifier trains the one-query readout and language adapters from the official backbone using binary labels alone. It first reaches its maximum validation accuracy (113/116) at epoch 3 of 15. At the fixed 0.5 threshold, it correctly identifies 73 of 86 positive and 28 of 30 normal test images. For Full, validation box F1@0.75 selects the checkpoint used for both the classifier and the generator.

The standalone presence head and decoder without binary guidance correctly classify the same 88 images and both misclassify two (Table~\ref{tab:branch-crossover}). Compared with Full's final output, the standalone head alone is correct on six images, Full alone on 13, and neither on two. Within Full, the decoder preserves the head's six incorrect predictions and introduces two additional false alarms.
\subsection{Presence Across Seeds and Calibration}

\begin{table*}[t]
\centering\small
\setlength{\heavyrulewidth}{.65pt}\setlength{\lightrulewidth}{.5pt}
\setlength{\tabcolsep}{7pt}\renewcommand{\arraystretch}{1.05}
\begin{tabular}{@{}lrrr@{}}\toprule
& & \multicolumn{2}{c}{Class-specific rates}\\
\cmidrule(l){3-4}
Configuration & Accuracy (mean $\pm$ SD) & Positive recall & Normal specificity\\\midrule
Full & $92.24\pm3.95$ &94.19&86.67\\
\addlinespace[2pt]
No binary guidance & $86.78\pm1.32$ &95.74&61.11\\
No geometry & $83.05\pm6.47$ &80.23&91.11\\
No cue view & $87.93\pm13.47$ &86.82&91.11\\\bottomrule
\end{tabular}
\caption{Image-level presence inferred from the generated box list, averaged over three concise-model seeds (\%). Recall uses the 86 positive test images; specificity uses the 30 normal images.}
\label{tab:presence}
\end{table*}
Compared with the configuration without binary guidance, Full has higher specificity on normal images (86.67\% vs.\ 61.11\%) and slightly lower positive recall (94.19\% vs.\ 95.74\%; Table~\ref{tab:presence}). These metrics infer image-level presence from any nonempty generated box list, regardless of overlap.

Each row of Table~\ref{tab:head-calibration} uses the same 116 test images (86 positive, 30 normal; 48 backgrounds) for one concise Full checkpoint. For predicted presence probabilities $p_i$ and labels $y_i$, AUROC is the fraction of the $86\times30=2{,}580$ positive--negative pairs in which the positive has the higher score; ties would count one-half, but none occur. The Brier score is $116^{-1}\sum_i(p_i-y_i)^2$. Our positive-class expected calibration error (ECE) is $\sum_b(n_b/116)|\bar p_b-\bar y_b|$ in five equal-width bins: $[0,.2),[.2,.4),[.4,.6),[.6,.8),[.8,1]$. Empty bins contribute zero.

The heads at seeds 42 and 44 have similar discrimination (AUROC 0.9527 and 0.9543), yet their Brier scores differ (0.0495 and 0.1100). Two high-confidence errors illustrate the distinction: the seed-42 head assigns $p=0.999600$ to a normal image showing a dark blue car, and the seed-44 head assigns $p=0.000210$ to a positive image showing an orange coupe. These diagnostics use each head's probabilities without post-hoc calibration. Shared backgrounds, few normal images, and sparsely populated bins limit the precision of the estimates.

\begin{table*}[t]
\centering\small
\setlength{\heavyrulewidth}{.65pt}\setlength{\lightrulewidth}{.5pt}
\setlength{\tabcolsep}{7pt}\renewcommand{\arraystretch}{1.05}
\begin{tabular}{@{}rr@{\hspace{1.7em}}rrr@{}}
\toprule
& & Discrimination & \multicolumn{2}{c}{Probability scores}\\
\cmidrule(lr){3-3}\cmidrule(l){4-5}
Seed & Epoch & AUROC $\uparrow$ & Brier $\downarrow$ & Five-bin ECE $\downarrow$ \\
\midrule
42 & 11 & 0.9527 & 0.0495 & 0.0497 \\
43 & 4  & 0.9686 & 0.0418 & 0.0338 \\
44 & 2  & 0.9543 & 0.1100 & 0.1244 \\
\bottomrule
\end{tabular}
\caption{Presence-head probability diagnostics for concise Full. Metrics are unitless; lower Brier score and ECE are better. Epochs were selected using validation F1@0.75, not these test diagnostics.}
\label{tab:head-calibration}
\end{table*}

\begin{figure*}[t]
\centering\includegraphics[width=\textwidth]{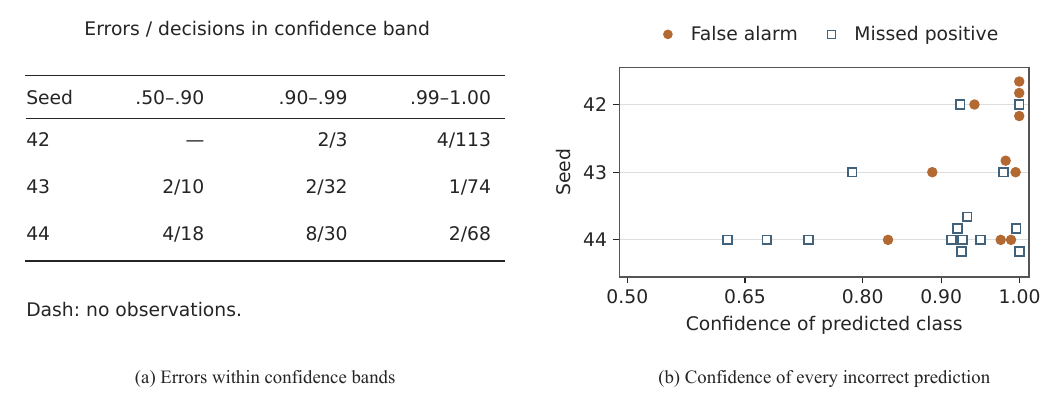}
\caption{\textbf{Confidence of first-pass presence predictions.}
For each Full presence head trained with concise explanations, $p$ is the probability assigned to presence and
$c=\max(p,1-p)$ the probability assigned to the predicted class at the fixed
0.5 threshold. (a) Errors and total predictions by confidence band;
each band includes its lower bound and the final band includes 1.
(b) Confidence of each misclassified image.}
\label{fig:confidence-r15}
\end{figure*}

All three heads make some errors with confidence of at least 0.99
(Figure~\ref{fig:confidence-r15}). At seed 42, 113 of 116 predictions fall
in this band, including four errors. The band counts give the denominator
for interpreting the error rate \cite{guo2017calibration}. They group
predictions by confidence in the predicted class; the ECE in
Table~\ref{tab:head-calibration} instead groups them by probability of presence.

\section{Explanation Format and Visual Cues}
\label{sec:rationaleaudit}

We compare the concise and five-step explanations from the seed-42 Full models used in the detection analysis (epochs 11 and 14, respectively, selected by validation F1@0.75). We measure length and format on all 116 paired test outputs, then examine how the explanations use visual cues on four images.

\subsection{Length and Format}
In Table~\ref{tab:rationale-length}, word and character counts cover only text inside the \texttt{<think>} tags. We count English words with internal apostrophes or hyphens and exclude numbers. Character counts include headings and internal whitespace, but not leading or trailing whitespace. The recorded completion-token count, in contrast, covers the entire generated response, including its answer.

\begin{table*}[t]
\centering\small
\setlength{\heavyrulewidth}{.65pt}\setlength{\lightrulewidth}{.5pt}
\setlength{\tabcolsep}{7pt}\renewcommand{\arraystretch}{1.04}
\begin{tabular}{@{}lrr@{}}
\toprule
Diagnostic & Concise paragraph & Five-step \\
\midrule
Mean explanation words & 38.92 & 170.29 \\
Median explanation words & 38 & 165 \\
Word-count range & 23--61 & 71--345 \\
\addlinespace[2pt]
Mean explanation characters & 223.31 & 1,016.61 \\
Median explanation characters & 220 & 984.5 \\
\addlinespace[2pt]
Mean complete-response tokens & 82.67 & 244.97 \\
Total complete-response tokens & 9,590 & 28,416 \\
\addlinespace[2pt]
Complete, unique wrapper tags & 116/116 & 116/116 \\
All five exact headings, once and in order & 0/116 & 116/116 \\
\bottomrule
\end{tabular}
\caption{Paired output diagnostics for seed-42 Full on the same 116 test images. Counts describe generation length and formatting, not explanation correctness.}
\label{tab:rationale-length}
\end{table*}

On every image, the concise model uses fewer explanation words, fewer explanation characters, and fewer total response tokens. Both models produce a nonempty explanation and a complete answer on all 116 images. Every five-step output contains all requested headings once and in order after whitespace normalization. Thus, missing or reordered headings do not explain the observed detection F1 difference.

\begin{figure*}[t]
\centering\includegraphics[width=\textwidth]{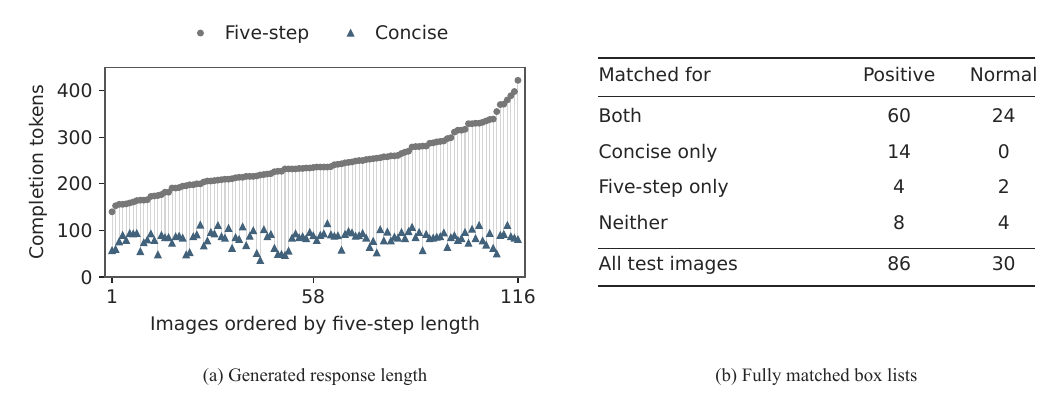}
\caption{\textbf{Response length and localization accuracy by explanation style.} The two Full models share seed 42 and use checkpoints selected by validation F1@0.75. (a) Each pair shows the complete response lengths in tokens for one of 116 test images. (b) Cells count images by whether each model returns a fully matched box list: every predicted and ground-truth box has a one-to-one match at IoU 0.75. A normal image requires an empty list.}
\label{fig:style-paired}
\end{figure*}

Of the 86 positive images, 14 have a fully matched box list only with concise supervision and four only with five-step supervision (Figure~\ref{fig:style-paired}). Of the 30 normal images, two receive a correct empty list only from five-step Full and none only from concise Full.

\subsection{Visual Cues in Four Paired Examples}
An AI assistant reviewed the original frames and both explanations for two positive and two normal images from four backgrounds. To select them independently of model outcomes, we ranked case IDs within each class by a hash of the ID and a fixed string, taking the first two from previously unselected backgrounds. The review considered the identified vehicle, its lane and orientation, the visual cues cited, and whether the stated directions supported the conclusion. The judgments in Table~\ref{tab:explanation-spotcheck} are the assistant's, rather than a blinded human assessment.

\begin{table*}[t]\centering\small
\setlength{\heavyrulewidth}{.65pt}\setlength{\lightrulewidth}{.5pt}
\setlength{\tabcolsep}{6pt}\renewcommand{\arraystretch}{1.02}
\begin{tabular}{@{}>{\raggedright\arraybackslash}p{.18\linewidth}>{\raggedright\arraybackslash}p{.34\linewidth}>{\raggedright\arraybackslash}p{.42\linewidth}@{}}
\toprule
Test case & Visual cues & Explanation errors\\\midrule
Silver compact by median (positive) & The foreground silver vehicle faces the camera on the junction-bound side of the median. Both outputs identify it. & The concise text cites a road grade not established by the image. Five-step cites the median and front features, but its lane assignment for a van ahead is uncertain.\\[3pt]
Central sedan by arrow (positive) & The arrow points away and the central silver sedan shows its front. & Concise localizes that sedan (IoU 0.865) without naming the arrow. Five-step selects a white vehicle at the edge (IoU 0) and attributes an unsupported side-street approach to it.\\[3pt]
Two front-facing sedans (normal) & Dark and white cars face the camera in lanes directed toward it, on one side of the double-yellow divider. Both lists are empty. & Five-step misidentifies and mislocates road-name text as a painted marking. The box list is correct despite this explanation error.\\[3pt]
Red dump truck (normal) & The front of the red truck is visible on the side of the median where lanes are directed toward the camera. Both lists are empty. & Concise misplaces a small car and describes it as facing away. Five-step assigns vehicles to lanes directed toward the camera but describes them as facing away while concluding that all are aligned.\\\bottomrule
\end{tabular}
\caption{\textbf{Visual cues cited by the concise and five-step models.} The comparison illustrates where each explanation agrees or conflicts with the image.}
\label{tab:explanation-spotcheck}
\end{table*}
In the central-sedan example, both models predict a wrong-way vehicle, but only the concise model localizes the central sedan. In the red dump truck example both correctly return an empty list despite errors in their descriptions of vehicle orientation. These examples show that a correct image-level judgment does not establish explanation accuracy. Estimating the frequency of such errors would require a larger sample, explicit scoring criteria, and independent human review.

\section{Comparison with WWD Detection and Traffic Reasoning}
\label{app:related-comparison}
Table~\ref{tab:related-comparison} distinguishes each system's inputs, predictions, and annotation targets. Several WWD detectors use road geometry, and recent driving benchmarks include natural-language reasoning annotations. WWD-Bench brings together spatially annotated visual cues, wrong-way vehicle bounding boxes, and alternative explanations for a single-image task: determining whether a vehicle's orientation conflicts with its lane's permitted direction. Visual cues and wrong-way vehicles are annotated separately because a cue can establish lane direction without lying inside the vehicle's bounding box.

The 2026 AI City Challenge includes TAR as its in-domain traffic-anomaly reasoning task and FETV as an out-of-domain traffic-violation task. FETV contains a wrong-way category alongside other traffic violations. Its released schema requests coarse grid positions, lane indices, attributes, and a caption, rather than per-vehicle bounding box coordinates. TAR uses object boxes as supplementary context for some training annotations. WWD-Bench evaluates a different target: predicted wrong-way vehicle bounding boxes matched to annotations by spatial IoU.

DRAMA provides risk-object boxes and captions, while nuReasoning combines object and map geometry with spatial, decision, and counterfactual reasoning annotations. WWD-Bench specializes region-grounded explanations to lane-direction conflicts, with separate cue and vehicle annotations, paired alternative explanations, and background-disjoint evaluation. This design supports analysis of vehicle localization and the visual cues cited in explanations, with cue annotations withheld at test time. Table~\ref{tab:related-comparison} compares task and annotation designs rather than detection accuracy across different datasets.

\begin{table*}[!tp]
\centering
\small
\setlength{\heavyrulewidth}{.65pt}\setlength{\lightrulewidth}{.5pt}
\setlength{\tabcolsep}{5pt}\renewcommand{\arraystretch}{1}
\begin{tabular}{@{}>{\raggedright\arraybackslash}p{.20\linewidth}>{\raggedright\arraybackslash}p{.33\linewidth}>{\raggedright\arraybackslash}p{.42\linewidth}@{}}
\toprule
Work & Input and directional evidence & Reported target and distinction from WWD-Bench\\
\midrule
Usmankhujaev et al.\ \shortcite{usmankhujaev2020wrong} & Video tracks crossing designated entry--exit regions. & Wrong-direction detection from temporal movement, rather than an explanation grounded in separately annotated visual cues.\\[4pt]
Haghighat and Sharma \shortcite{haghighat2023ptz} & Traffic video with adaptation to pan--tilt--zoom camera views. & WWD monitoring under changing views; our static-image protocol does not use a vehicle trajectory.\\[4pt]
Liu et al.\ \shortcite{liu2026adaptive} & Road segmentation, historical trajectories, camera recalibration, and temporal filtering. & Track/event-level alarms; visual cues are used computationally rather than supplied as alternative textual explanation targets.\\[4pt]
Kim et al.\ \shortcite{kim2026lidar} & Roadside LiDAR tracks and lane directions from an HD map. & Early event detection from heading and predicted paths; our inputs are road photographs without LiDAR or an HD map.\\[4pt]
Majumder et al.\ \shortcite{majumder2026wwd} & Single-frame front/rear vehicle classes and Hough-based road boundaries. & Right-/wrong-way vehicle detection; our benchmark additionally pairs independent visual cue annotations with explanations.\\[4pt]
FETV \cite{abduljawad2026fetv} & Fisheye traffic clips; seven violation/no-violation categories, including WWD. & Structured attributes, grid positions, lane indices, and captions, rather than spatial-IoU evaluation of wrong-way vehicle bounding boxes.\\[4pt]
TAR / TAR-Bench \cite{zhang2026tar} & CCTV video; question answering, temporal reasoning, and scene understanding. & Video reasoning traces and event explanations; our protocol instead pairs image-level visual cue annotations with wrong-way vehicle bounding boxes.\\[4pt]
RoadSafe365 \cite{liu2026roadsafe} & Dashcam and surveillance video with safety-event attributes, including wrong-way events. & Multiple-choice QA and dense captions; our task requires a box for each annotated wrong-way vehicle.\\[4pt]
DRAMA \cite{malla2023drama} & Ego-driving clips with risk-relevant objects and interactions. & Joint risk-object localization and captioning; our labels target WWD lane-direction conflicts rather than general ego-driving risks.\\[4pt]
nuReasoning \cite{huang2026nureasoning} & Multi-view video, LiDAR, maps, objects, and spatial/decision/counterfactual annotations. & Broad reasoning and planning evaluation; our protocol isolates single-image WWD grounding with alternative explanation supervision.\\[4pt]
\midrule
WWD-Bench (ours) & Single road image; visual-cue annotations are used only during training. & Wrong-way vehicle bounding boxes, separate visual cue annotations, five-step and concise explanations, with known shared backgrounds kept in one split.\\
\bottomrule
\end{tabular}
\caption{\textbf{Task and annotation comparison.} Descriptions summarize the cited task definitions, not a ranking of accuracy or scale. WWD-Bench focuses on the link between spatially identified visual cues and a wrong-way vehicle.}
\label{tab:related-comparison}
\end{table*}

\FloatBarrier
\clearpage
\section*{Acknowledgements}
Experiments used the Cheaha high-performance computing system at the University of Alabama at Birmingham.
\paragraph{Use of AI Tools.}
ChatGPT and OpenAI Codex were used to assist code development, result checking, figure preparation, and manuscript drafting and revision. Model-assisted annotation review is described in Appendix~\ref{app:data}. The authors retain responsibility for the content.
\bibliographystyle{named}
\bibliography{references,references_r04,visual_additions/diagnostics_refs_r15,related_additions_r24}

\begin{thebibliography}{}

\bibitem[\protect\citeauthoryear{Abduljawad \bgroup \em et al.\egroup }{2026}]{abduljawad2026fetv}
Ahmed Abduljawad, S.~S. Mohanrasu, Nadeem~Shahid Shaik, Ming-Ching Chang, Jun-Wei Hsieh, and Munkhjargal Gochoo.
\newblock {FETV}: Traffic violation report generation from fisheye camera systems.
\newblock In {\em Computer Vision -- ECCV 2026 Workshops}, 2026.
\newblock AI City Challenge Workshop.

\bibitem[\protect\citeauthoryear{Bai \bgroup \em et al.\egroup }{2025}]{qwen2025qwen3vl}
Shuai Bai, Yuxuan Cai, Ruizhe Chen, et~al.
\newblock {Qwen3-VL} technical report.
\newblock {\em arXiv preprint arXiv:2511.21631}, 2025.

\bibitem[\protect\citeauthoryear{Bolya \bgroup \em et al.\egroup }{2020}]{bolya2020tide}
Daniel Bolya, Sean Foley, James Hays, and Judy Hoffman.
\newblock {TIDE}: A general toolbox for identifying object detection errors.
\newblock In {\em European Conference on Computer Vision}, pages 558--573, 2020.

\bibitem[\protect\citeauthoryear{Carion \bgroup \em et al.\egroup }{2020}]{carion2020detr}
Nicolas Carion, Francisco Massa, Gabriel Synnaeve, Nicolas Usunier, Alexander Kirillov, and Sergey Zagoruyko.
\newblock End-to-end object detection with transformers.
\newblock In {\em European Conference on Computer Vision}, 2020.

\bibitem[\protect\citeauthoryear{Chen \bgroup \em et al.\egroup }{2022}]{chen2022pix2seq}
Ting Chen, Saurabh Saxena, Lala Li, David~J. Fleet, and Geoffrey Hinton.
\newblock {Pix2Seq}: A language modeling framework for object detection.
\newblock In {\em International Conference on Learning Representations}, 2022.

\bibitem[\protect\citeauthoryear{Guo \bgroup \em et al.\egroup }{2017}]{guo2017calibration}
Chuan Guo, Geoff Pleiss, Yu~Sun, and Kilian~Q. Weinberger.
\newblock On calibration of modern neural networks.
\newblock In {\em Proceedings of the 34th International Conference on Machine Learning}, volume~70, pages 1321--1330, 2017.

\bibitem[\protect\citeauthoryear{Haghighat and Sharma}{2023}]{haghighat2023ptz}
Arya Haghighat and Anuj Sharma.
\newblock A computer vision-based deep learning model to detect wrong-way driving using pan--tilt--zoom traffic cameras.
\newblock {\em Computer-Aided Civil and Infrastructure Engineering}, 38(1):119--132, 2023.

\bibitem[\protect\citeauthoryear{Haroon \bgroup \em et al.\egroup }{2026}]{haroon2026wrongway}
Saquib Haroon, Yu-Min Yang, Brian~C. Tefft, and Jessica McDonough.
\newblock Fatal wrong-way crashes on divided highways, united states, 2014--2023.
\newblock Research brief, AAA Foundation for Traffic Safety, Washington, DC, March 2026.

\bibitem[\protect\citeauthoryear{Hoiem \bgroup \em et al.\egroup }{2012}]{hoiem2012diagnosing}
Derek Hoiem, Yodsawalai Chodpathumwan, and Qieyun Dai.
\newblock Diagnosing error in object detectors.
\newblock In {\em European Conference on Computer Vision}, pages 340--353, 2012.

\bibitem[\protect\citeauthoryear{Hu \bgroup \em et al.\egroup }{2022}]{hu2022lora}
Edward~J. Hu, Yelong Shen, Phillip Wallis, Zeyuan Allen-Zhu, Yuanzhi Li, Shean Wang, Lu~Wang, and Weizhu Chen.
\newblock {LoRA}: Low-rank adaptation of large language models.
\newblock In {\em International Conference on Learning Representations}, 2022.

\bibitem[\protect\citeauthoryear{Huang \bgroup \em et al.\egroup }{2026}]{huang2026nureasoning}
Zhiyu Huang, Johnson Liu, Rui Song, Xuewei Qi, Yiluan Guo, Zewei Zhou, Hanyin Zhang, Mingxuan Gao, Valeria Xu, Jiali Chen, Yun Zhang, Tianhui Cai, Ruining Yang, Yishan Shen, and Jiaqi Ma.
\newblock {nuReasoning}: A reasoning-centric dataset and benchmark for long-tail autonomous driving.
\newblock {\em arXiv preprint arXiv:2605.31572}, 2026.

\bibitem[\protect\citeauthoryear{Kim \bgroup \em et al.\egroup }{2018}]{kim2018bddx}
Jinkyu Kim, Anna Rohrbach, Trevor Darrell, John Canny, and Zeynep Akata.
\newblock Textual explanations for self-driving vehicles.
\newblock In {\em European Conference on Computer Vision}, pages 563--578, 2018.

\bibitem[\protect\citeauthoryear{Kim \bgroup \em et al.\egroup }{2026}]{kim2026lidar}
Minsoo Kim, Pillsu Kim, Hoyeong Shin, and Woosuk Sung.
\newblock A roadside {LiDAR} and {HD-Map} framework for early wrong-way driving detection.
\newblock {\em Sensors}, 26(21):6770, 2026.

\bibitem[\protect\citeauthoryear{Li \bgroup \em et al.\egroup }{2026}]{li2026unitraffic}
Peng Li, Qianqian Xu, Shilong Bao, Yangbangyan Jiang, and Qingming Huang.
\newblock {UniTraffic-Agent}: Unified traffic video reasoning for {AI City Challenge 2026 Track 3} with two out-of-domain evaluations.
\newblock In {\em Computer Vision -- ECCV 2026 Workshops}, 2026.

\bibitem[\protect\citeauthoryear{Liu \bgroup \em et al.\egroup }{2023}]{liu2023visual}
Haotian Liu, Chunyuan Li, Qingyang Wu, and Yong~Jae Lee.
\newblock Visual instruction tuning.
\newblock In {\em Advances in Neural Information Processing Systems}, volume~36, 2023.

\bibitem[\protect\citeauthoryear{Liu \bgroup \em et al.\egroup }{2026a}]{liu2026adaptive}
Dian Liu, Xiaomei Yuan, Zening Zhang, Lambert Zhang, Haoxiang Wang, and Yang Liu.
\newblock Adaptive calibration and spatio-temporal filtering for robust highway wrong-way driving detection.
\newblock {\em Frontiers in Future Transportation}, 7:1935771, 2026.

\bibitem[\protect\citeauthoryear{Liu \bgroup \em et al.\egroup }{2026b}]{liu2026roadsafe}
Xinyu Liu, Darryl~C. Jacob, Yuxin Liu, Xinsong Du, Muchao Ye, Bolei Zhou, and Pan He.
\newblock Understanding real-world traffic safety through {RoadSafe365} benchmark.
\newblock {\em arXiv preprint arXiv:2602.07212}, 2026.

\bibitem[\protect\citeauthoryear{Majumder \bgroup \em et al.\egroup }{2026}]{majumder2026wwd}
Anik Majumder, Joya Mallick, Dhrubajyoti Das, Avishek Chowdhury, and Shrabanti Debi.
\newblock Advancing traffic safety in dense urban settings: A robust real-time wrong-way driving detection system with hough transform and {YOLOv5}.
\newblock {\em IET Image Processing}, 20(1):e70322, 2026.

\bibitem[\protect\citeauthoryear{Malla \bgroup \em et al.\egroup }{2023}]{malla2023drama}
Srikanth Malla, Chiho Choi, Isht Dwivedi, Joon~Hee Choi, and Jiachen Li.
\newblock {DRAMA}: Joint risk localization and captioning in driving.
\newblock In {\em Proceedings of the IEEE/CVF Winter Conference on Applications of Computer Vision}, pages 1043--1052, 2023.

\bibitem[\protect\citeauthoryear{{NTSB}}{2012}]{ntsb2012wrongway}
{NTSB}.
\newblock Wrong-way driving.
\newblock Highway Special Investigation Report NTSB/SIR-12/01, National Transportation Safety Board, Washington, DC, 2012.

\bibitem[\protect\citeauthoryear{Park \bgroup \em et al.\egroup }{2018}]{park2018multimodal}
Dong~Huk Park, Lisa~Anne Hendricks, Zeynep Akata, Anna Rohrbach, Bernt Schiele, Trevor Darrell, and Marcus Rohrbach.
\newblock Multimodal explanations: Justifying decisions and pointing to the evidence.
\newblock In {\em Proceedings of the IEEE Conference on Computer Vision and Pattern Recognition}, pages 8779--8788, 2018.

\bibitem[\protect\citeauthoryear{Rahman \bgroup \em et al.\egroup }{2020}]{rahman2020wrongway}
Zillur Rahman, Amit~Mazumder Ami, and Muhammad~Ahsan Ullah.
\newblock A real-time wrong-way vehicle detection based on {YOLO} and centroid tracking.
\newblock In {\em 2020 IEEE Region 10 Symposium (TENSYMP)}, pages 916--920, 2020.

\bibitem[\protect\citeauthoryear{Rezatofighi \bgroup \em et al.\egroup }{2019}]{rezatofighi2019giou}
Hamid Rezatofighi, Nathan Tsoi, JunYoung Gwak, Amir Sadeghian, Ian Reid, and Silvio Savarese.
\newblock Generalized intersection over union: A metric and a loss for bounding box regression.
\newblock In {\em IEEE/CVF Conference on Computer Vision and Pattern Recognition}, 2019.

\bibitem[\protect\citeauthoryear{Shao \bgroup \em et al.\egroup }{2024}]{shao2024visualcot}
Hao Shao, Shengju Qian, Han Xiao, Guanglu Song, Zhuofan Zong, Letian Wang, Yu~Liu, and Hongsheng Li.
\newblock Visual {CoT}: Advancing multi-modal language models with a comprehensive dataset and benchmark for chain-of-thought reasoning.
\newblock {\em arXiv preprint arXiv:2403.16999}, 2024.

\bibitem[\protect\citeauthoryear{Sima \bgroup \em et al.\egroup }{2024}]{sima2024drivelm}
Chonghao Sima, Katrin Renz, Kashyap Chitta, Li~Chen, Hanxue Zhang, Chengen Xie, Jens Bei{\ss}wenger, Ping Luo, Andreas Geiger, and Hongyang Li.
\newblock {DriveLM}: Driving with graph visual question answering.
\newblock In {\em European Conference on Computer Vision}, 2024.

\bibitem[\protect\citeauthoryear{Suttiponpisarn \bgroup \em et al.\egroup }{2022}]{suttiponpisarn2022autonomous}
Pintusorn Suttiponpisarn, Chalermpol Charnsripinyo, Sasiporn Usanavasin, and Hiro Nakahara.
\newblock An autonomous framework for real-time wrong-way driving vehicle detection from closed-circuit televisions.
\newblock {\em Sustainability}, 14(16):10232, 2022.

\bibitem[\protect\citeauthoryear{Usmankhujaev \bgroup \em et al.\egroup }{2020}]{usmankhujaev2020wrong}
Saidasul Usmankhujaev, Shokhrukh Baydadaev, and Kwon~Jang Woo.
\newblock Real-time, deep learning based wrong direction detection.
\newblock {\em Applied Sciences}, 10(7):2453, 2020.

\bibitem[\protect\citeauthoryear{Zhang \bgroup \em et al.\egroup }{2026}]{zhang2026tar}
Han Zhang, Yilin Zhao, Zaid~Pervaiz Bhat, Zheng Tang, Varun Praveen, Vidya~N. Murali, David~C. Anastasiu, and Tomasz Kornuta.
\newblock From detection to understanding: {TAR} and {TAR-Bench} for multi-task traffic anomaly reasoning.
\newblock {\em arXiv preprint arXiv:2608.10317}, 2026.

\end{thebibliography}

\end{document}